\documentclass[10pt,a4paper]{article}
\usepackage[T1]{fontenc}
\usepackage{lmodern}
\usepackage[a4paper,left=24mm,right=24mm,top=21mm,bottom=21mm,headheight=21pt,headsep=13pt,footskip=28pt]{geometry}
\usepackage{amsmath,amssymb,graphicx,booktabs,tabularx,caption,fancyhdr}
\usepackage[table]{xcolor}
\usepackage{hyperref}
\definecolor{Ink}{HTML}{162841}
\definecolor{Sea}{HTML}{006F67}
\definecolor{Mute}{HTML}{405669}
\definecolor{Rule}{HTML}{B6CDCD}
\hypersetup{pdftitle={DM1-Flash: Towards Dexterous Intelligence},pdfauthor={Dexmal Team},
 pdfsubject={Embodied reasoning and continuous robot control},colorlinks=true,
 linkcolor=Sea,urlcolor=Sea,citecolor=Sea,bookmarksnumbered=true,pdfdisplaydoctitle=true}
\graphicspath{{figures/}}
\renewcommand{\headrule}{\hbox to\headwidth{\color{Rule}\leaders\hrule height 0.45pt\hfill}}
\fancypagestyle{opening}{\fancyhead{}\renewcommand{\headrule}{}}
\renewcommand{\arraystretch}{1.16}
\makeatletter
\renewcommand\section{\@startsection{section}{1}{0pt}{-12pt plus -2pt}{4pt}{\sffamily\bfseries\color{Ink}\fontsize{16}{19}\selectfont}}
\renewcommand\subsection{\@startsection{subsection}{2}{0pt}{-9pt plus -1pt}{2pt}{\sffamily\bfseries\color{Sea}\fontsize{12.6}{15}\selectfont}}
\renewcommand\subsubsection{\@startsection{subsubsection}{3}{0pt}{-7pt}{1pt}{\sffamily\bfseries\color{Ink}\fontsize{11.1}{13.6}\selectfont}}
\makeatother
\DeclareCaptionLabelSeparator{periodspace}{.\enspace}
\newcommand{\fig}[1]{Figure~\ref{fig:#1}}
\newcommand{\tab}[1]{Table~\ref{tab:#1}}
\newcommand{\lead}[1]{\textbf{\color{Ink}#1.}\enspace}
\newcommand{\ours}{\textcolor{Sea}{\textbf{DM1-Flash}}}

\newcommand{\plate}[4][1]{%
  \par\addvspace{8pt}\noindent\begin{minipage}{\linewidth}
  \captionsetup{type=figure}\platebody[#1]{#2}{#3}{#4}
  \end{minipage}\par\addvspace{7pt}}
\newcommand{\caseplate}[4][1]{%
  \par\addvspace{6pt}\noindent\begin{minipage}{\linewidth}
  \casebody[#1]{#2}{#3}{#4}
  \end{minipage}\par\addvspace{6pt}}
\newenvironment{floatingplate}{%
  \begin{figure}[!htbp]\let\plate\platebody\let\caseplate\casebody}
  {\end{figure}}
\newcommand{\casefig}[1]{\hyperref[case:#1]{Figure~\ref*{fig:cases}#1}}
\newenvironment{results}[2]{\par\addvspace{7pt}\noindent\begin{minipage}{\linewidth}
  \captionsetup{type=table}\caption{#2}\label{tab:#1}\centering\small
  \arrayrulecolor{Rule}}{\end{minipage}\par\addvspace{7pt}}

\newenvironment{floatingresults}[2]{%
  \begin{table}[!htbp]\caption{#2}\label{tab:#1}\centering\small
  \arrayrulecolor{Rule}}{\end{table}}
\newcommand{\ctx}{C_{\phi}}
\newcommand{\sg}{\operatorname{sg}}
\newcommand{\cfm}{\mathcal{L}_{\mathrm{CFM}}}
\newcommand{\lm}{\mathcal{L}_{\mathrm{LM}}}
\newcommand{\obs}{\mathcal{O}}
\newcommand{\act}{\mathbf{a}}
\newcommand{\eps}{\boldsymbol{\epsilon}}
\newcommand{\E}{\mathbb{E}}

\begin{document}
\thispagestyle{opening}
\pdfbookmark[1]{DM1-Flash}{title}
\noindent\includegraphics[width=33mm,alt={Dexmal}]{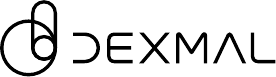}\hfill
\raisebox{6.5pt}{\sffamily\normalsize\color{Mute}Technical Report}\par
\vspace{12pt}
{\color{Sea}\hrule height 1.5pt}
\vspace{14pt}
{\sffamily\bfseries\color{Ink}\fontsize{23}{27}\selectfont DM1-Flash: Towards Dexterous Intelligence\par}
\vspace{3pt}
{\sffamily\fontsize{13.5}{16}\selectfont\hyperlink{authors.1}{Dexmal Team}\par}
\vspace{8pt}
{\sffamily\large\bfseries\color{Ink}Abstract\par}
\begingroup
\fontsize{10.6}{13.6}\selectfont

Open-world manipulation requires \emph{dexterous intelligence}, the ability to integrate reasoning with precise motor control. We introduce \textbf{DM1-Flash}, a lightweight 5B-parameter robot foundation model that unifies both capabilities within a single policy. DM1-Flash combines text recognition, logical reasoning, and task planning with precise manipulation and closed-loop error correction.
We pretrain DM1-Flash on over one million hours of embodied data and large-scale multimodal corpora, explicitly supervising the reasoning behind demonstrated actions. We align action plans with continuous movements and use a unified action representation across robot embodiments. We then refine the policy through online learning on over 1,500 simulated tasks.

Across 178 real-world manipulation tasks, DM1-Flash achieves a zero-shot success rate of 62.92\%, outperforming DM0.5 (24.16\%) and Skydive (34.27\%) while approaching GPT-6.3 Astra (74.16\%). It completes tasks in 64\,s on average, substantially faster than Skydive (265\,s) and GPT-6.3 Astra (1,028\,s). Across eight robot configurations, its mean zero-shot success rate exceeds that of DM0.5 by more than 30 percentage points.
The same model demonstrates strong visual understanding across 13 vision--language benchmarks and achieves competitive results on RoboChallenge Zero, LIBERO-PRO, RoboLab, and RoboDojo-Sim without benchmark-specific fine-tuning. After fine-tuning for humanoid mobile manipulation, DM1-Flash sets a new state of the art on LocoManiLab.

We release the model weights and inference code at \url{https://github.com/dexmal/opendm}.

\par\endgroup
\vfill
\plate{01-performance}{overview}{\textbf{Zero-shot manipulation on physical robots.} (a) Task success rates for the DM series, GPT-6.3 Astra, and Skydive. (b) Execution times for successful trials of DM1-Flash, GPT-6.3 Astra, and Skydive.}
\vfill
{\color{Rule}\hrule}\vspace{4pt}

\clearpage
\section{Introduction}

Dexterous manipulation requires intelligence. Even a single grasp involves deciding what to pick up, where to make contact, and when to close the gripper. Consider a robot asked to put a blue pen in a holder and retrieve ``the other pen''. It must determine which pen to grasp and how to lift it out without disturbing the blue one. We call this integration of reasoning and precise motor control \emph{dexterous intelligence}.

Learning these two capabilities from demonstrations poses a fundamental challenge. Many robot policies are trained to predict actions from visual observations and language instructions~\cite{rt2,oxe,octo}. Demonstrations capture the movements in detail, but the reasoning behind each action often remains implicit.

We introduce \textbf{DM1-Flash}, a lightweight 5B-parameter robot foundation model that unifies reasoning and dexterous manipulation within a single policy. A central question in its design is \emph{what a robot should learn from each demonstration}. During large-scale pretraining, we explicitly supervise the reasoning behind actions, align action plans with the movements they guide, and represent those movements consistently across embodiments.

\textbf{Learning to reason from demonstrations.}
Building on prior work~\cite{inner,ecot}, we pair selected trajectory segments with reasoning traces and action plans. To prevent information leakage, we assess task progress from past and current observations alone, then use subsequent frames to infer intent. We construct counterfactual examples by varying task constraints and object arrangements to discourage reasoning shortcuts.

\textbf{Aligning reasoning with continuous control.}
A robot may plan its next grasp while its gripper is still withdrawing from the previous object. The reasoning trace can span several steps, but the action plan describes only the short trajectory segment used to supervise the action expert.

\textbf{Unifying action representations across embodiments.}
Even a simple movement such as retracting the gripper can have different numerical representations across robots. We define a tool center point (TCP) frame for each robot--gripper pair using consistent geometric conventions for the origin and axes. We express motion relative to this frame and gripper actions as changes in aperture.

We pretrain DM1-Flash on over one million hours of embodied data and large-scale multimodal corpora. We then refine the action expert online using expert corrections across more than 1,500 simulated tasks. Our experiments examine how reasoning affects real-world manipulation and how well DM1-Flash generalizes across tasks and embodiments.

\begin{itemize}
\setlength{\itemsep}{2pt}

\item \textbf{Real-world manipulation and reasoning.}
Across 178 real-world tasks (\fig{overview}), DM1-Flash achieves a zero-shot success rate of 62.92\%, outperforming DM0.5 (24.16\%) and Skydive (34.27\%) while approaching GPT-6.3 Astra (74.16\%). It completes 24.86 tasks per hour, compared with 3.94 for Skydive and 2.26 for GPT-6.3 Astra. Disabling explicit reasoning at inference lowers success by 8.05 percentage points to 54.87\%, with declines under 15 of 17 generalization conditions.

\item \textbf{Cross-embodiment generalization.}
DM1-Flash outperforms DM0.5 on all eight robot configurations, improving the mean zero-shot success rate by 37.34 percentage points. These include a custom-built heterogeneous bimanual robot, a morphology entirely absent from training.

\item \textbf{General visual understanding.}
The same 5B model scores 76.39 on average across 13 vision--language benchmarks, ahead of PhysBrain 1.5-8B (74.35) and Hy-E-VLM-1.0 (71.44). It outperforms both on all four spatial localization and placement benchmarks.

\item \textbf{Public robotics benchmarks.}
Without benchmark-specific fine-tuning, DM1-Flash achieves a Pareto-optimal trade-off between success rate (35.00\%) and mean trial time (166\,s) on RoboChallenge Zero. The same model ranks first in success rate on LIBERO-PRO and RoboLab and outscores Claude Opus 5.5 and GPT-6 Astra on RoboDojo-Sim. After fine-tuning for humanoid mobile manipulation, it sets a new state of the art on LocoManiLab.

\end{itemize}

We believe that richer supervision for each demonstration can amplify the benefits of scaling up robot datasets. When robots learn through interaction, scale extends to the number and diversity of tasks they encounter in simulation and the physical world. DM1-Flash explores both directions as a step toward \emph{dexterous intelligence}. We release the model weights and inference code to support further research.
\section{Embodied reasoning}
\begingroup
\setlength{\topsep}{3pt}\setlength{\partopsep}{0pt}
\setlength{\parskip}{3.5pt plus 1pt minus 1pt}

Many robot foundation models predict continuous actions directly from multi-view images and language instructions~\cite{pi0}. This approach works well for many short-horizon tasks. In more complex settings, a robot must reason about both \emph{what to do} and \emph{how to move}. It must interpret task constraints, assess the outcome of previous actions, and determine its next subgoal. Even with a clear subgoal, the robot must decide where to make contact, how to approach the target, and how to avoid collisions.

To make these decisions explicit during large-scale pretraining, we pair selected segments of robot demonstrations with a structured chain of thought (CoT)~\cite{cot,ecot}. Each CoT consists of a reasoning trace and an action plan. The reasoning trace can span multiple task steps, while the action plan describes the movements within the current execution window. We jointly train DM1-Flash to generate the CoT and use it to predict the continuous actions demonstrated within that same window.

\subsection{Structure of the CoT}

At each decision point, DM1-Flash generates the CoT autoregressively from the task instruction, past observations, and current multi-view images.

\lead{Thinking}
To decide \emph{what to do} next, DM1-Flash assesses the outcome of the previous step by comparing past observations with current views from multiple cameras. When it detects a missed grasp, a collision, or an unstable placement, the model diagnoses the cause and plans a correction. After a successful step, it infers the next subgoal from the current state of the scene. This may require applying implicit sorting rules, satisfying combinatorial constraints, or reasoning through a sequence of conditions. In such cases, the model evaluates candidate solutions against the task instruction and the observed scene to identify the target object and its destination.

The model then considers \emph{how to move}. It combines views from multiple cameras to assess which objects are in contact and how much space is available for manipulation. To reduce the risk of slippage, the model uses the target object's shape and orientation to decide where to grasp it and in which direction to apply force. It also considers occlusions, nearby obstacles, and the current arm pose to assess clearance and anticipate collisions.

\lead{Answer}
The reasoning trace (\emph{Thinking}) explains why a particular movement is appropriate given the task and the scene. The action plan (\emph{Answer}) specifies how the robot should move during the current execution window. It identifies the target object and describes the direction and timing of motion, the gripper state, and the relevant spatial constraints. To predict continuous actions, the action expert uses both parts of the CoT together with the visual observations and the task instruction.

\subsection{Constructing embodied reasoning data}

To supervise both the reasoning trace and the action plan, we annotate key decision points in trajectories from three complementary sources. In teleoperated demonstrations, experts perform multistep tasks from start to finish. Intervention trajectories capture how experts take over and correct execution errors, providing examples of closed-loop recovery~\cite{sirius}. We supplement these trajectories with rule-based demonstrations in simulation to cover tasks involving complex rules and conditional reasoning.

Raw trajectories record multi-view observations and robot actions but leave the reasoning behind each decision implicit. To generate CoT supervision at scale, we use a frontier multimodal model to annotate key decision points offline. This process can lead to information leakage and reasoning shortcuts.

\lead{Preventing information leakage}
Unlike the policy at execution time, the annotator has access to the entire trajectory. Future observations can help the annotator infer what the demonstrator intends to do, but they may also reveal outcomes that the policy cannot yet observe. For example, when the gripper closes around an object, the annotator may already know from later frames that the grasp succeeds. The policy, however, cannot confirm success until it sees the object lift off the table.

To prevent future information from influencing the assessment of the current state, we separate state verification from intent inference in a two-stage annotation procedure.

\begin{itemize}
    \item \emph{State verification.} The annotator receives only the task instruction, past keyframes, and current observations. It relies solely on the visual evidence available at that point to record the states of the robot and the objects in the scene, along with the steps already completed.

    \item \emph{Intent inference.} The annotator examines subsequent actions and observations to infer the demonstrator's immediate intent. It then generates the reasoning trace (\emph{Thinking}) and action plan (\emph{Answer}). All statements about the current state and completed steps must be grounded exclusively in the first-stage record. For actions yet to be executed, the annotator describes only the intended physical effects, without assuming success.
\end{itemize}

\lead{Mitigating reasoning shortcuts}
Even with an accurate account of the current state, the annotator may bypass the reasoning needed to identify the target. For example, after seeing which object the demonstrator picks up, the annotator may work backward to justify that choice without independently examining the scene or evaluating the task constraints.

To encourage reasoning grounded in visual evidence and task constraints, we adopt two complementary strategies.

\begin{itemize}
    \item \emph{Independent scene analysis.} The annotator first examines the scene independently and determines which candidates satisfy the task constraints. Only then does it match these candidates to the target indicated by the instruction or demonstration. In text recognition tasks, for example, we mask the target phrase in the instruction and ask the annotator to locate and transcribe all visible text. We then reveal the full instruction so that the annotator can identify the target.

    \item \emph{Counterfactual examples.} We construct counterfactual training examples by varying the constraints specified in the instruction or the initial arrangement of objects. These examples encourage the policy to select targets based on fine-grained visual evidence and task-specific constraints, reducing its reliance on positional biases, the visual salience of foreground objects, and scene priors.
\end{itemize}

\par\endgroup
\begin{floatingplate}
\plate[0.84]{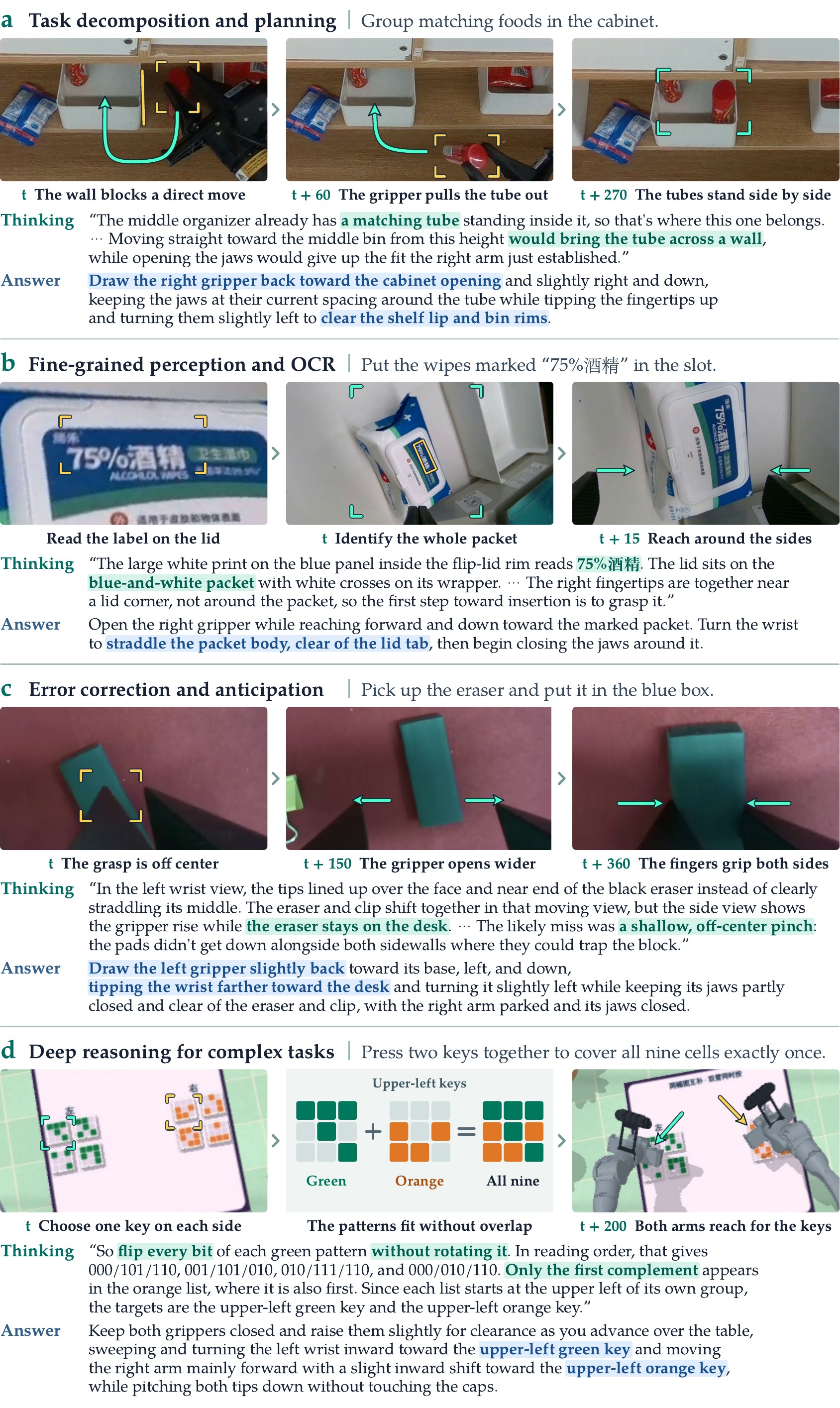}{annotations}{\textbf{Four examples of embodied reasoning from the training data.} Panels a--c show demonstrations on physical robots, and panel d shows a simulated demonstration. An abbreviated task instruction appears beside each panel heading. \emph{Thinking} shows excerpts from the original reasoning annotation for demonstration step \(t\), with ellipses marking omissions. \emph{Answer} gives the full action plan for the corresponding execution window.}
\end{floatingplate}

\fig{annotations} illustrates how we annotate four forms of embodied reasoning. In each example, \emph{Thinking} explains how the available visual evidence and task constraints inform a decision, while \emph{Answer} specifies the movements planned for the current execution window.

\looseness=-1
\lead{Task decomposition and planning}
Instructions for long-horizon tasks often specify only the desired final state, leaving the order of operations, sorting rules, and motion paths implicit. In the pantry task (\fig{annotations}a), a candy tube already stands upright in the middle bin, suggesting that the matching tube belongs beside it in the same orientation. The reasoning trace explains why this placement requires an intermediate step. A bin wall blocks the direct path, so the current action plan calls for the right gripper to draw back. The right arm can then guide the tube smoothly into the empty space. The gripper should release the tube and withdraw only once the tube is stable.

\lead{Fine-grained perception and OCR}
In open environments, text on packaging, labels, or interfaces can help distinguish objects whose type or specifications are difficult to determine from appearance alone. In \fig{annotations}b, the task is to place the packet of disinfecting wipes labeled \emph{75\% alcohol} in a slot. Only the wrist camera shows the Chinese text printed just inside the rim of the blue flip-top lid. The reasoning trace links the lid in this close-up to the blue-and-white packet beneath it in the wider view. The action plan therefore directs the gripper to reach around the body of the packet.

\looseness=-1
\lead{Error correction and anticipation}
To support real-time error recovery, we compare the scene at the current decision point with the scene just before the failed action. This comparison helps us identify the likely cause of the failure and describe the planned correction. In \fig{annotations}c, the reasoning trace draws on two camera views to explain a missed grasp. The side view shows the wrist rising while the eraser remains on the table. The wrist view suggests that the fingers were off center and did not reach far enough down the sides of the eraser. The corrective plan calls for the left arm to move back and to the left as the wrist tilts downward, leaving room to reopen the gripper and realign the fingers.

\lead{Deep reasoning for complex tasks}
Some manipulation tasks require the robot to derive a rule from the task constraints and apply it to evaluate multiple candidate solutions. In \fig{annotations}d, the task is to press two keys simultaneously, one from each of two groups of four. The correct choice depends on how the two \(3\times 3\) patterns fit together. When superimposed in their original orientations, they must cover all nine cells without overlap. The reasoning trace lists the complement of each green pattern on the left. Comparing these complements with the orange patterns on the right yields a single match among the 16 possible pairs. The resulting action plan directs each gripper toward the upper-left key on its side in preparation for the simultaneous press.

\subsection{Aligning reasoning with action}

We train DM1-Flash to translate reasoning into action by pairing each CoT annotation with the corresponding segment of a demonstrated trajectory. Effective alignment requires these pairs to cover a broad range of manipulation behaviors. Within each pair, the action plan must accurately describe the movements performed during the corresponding execution window.

\lead{Diversity of reasoning--action pairs}
If CoT annotations cover only a narrow range of behaviors, the model receives little guidance on how to translate plans into motion in other situations. We therefore sample decision points across tasks and at different stages of execution. In pick-and-place tasks, for example, the annotations cover how the robot approaches and grasps an object, carries it to its destination, sets it down, and releases it. For a given goal, the paired examples span a range of approach paths, grasp poses, and arm trajectories.
We sample decision points more densely around operator interventions. These examples show how a corrective plan translates into movements such as repositioning the gripper to retry a failed grasp or steering the arm around an obstacle.

\lead{Temporal alignment}
An action plan can be correct for the task as a whole yet describe the wrong movement for the current execution window. In \fig{annotations}a, for example, \emph{Thinking} identifies the middle bin as the destination for the candy tube. Before the robot can place the tube in the bin, the right gripper must draw it back to clear the divider. Describing the placement in \emph{Answer} at this point would pair a placement plan with a withdrawal trajectory.
We therefore use the same short segment of the demonstration to annotate \emph{Answer} and to supervise continuous action prediction. Here, \emph{Answer} directs the right gripper to draw back while maintaining its grasp on the tube and tilting its fingertips upward to clear the shelf lip and bin rims.
\section{Training data}

\subsection{Data sources and quality control}

To train DM1-Flash, we combine more than one million hours of embodied data with multimodal corpora. The embodied data include egocentric videos, recordings made with the Universal Manipulation Interface (UMI)~\cite{umi}, and real-world and simulated manipulation trajectories across a range of robot embodiments. We also incorporate publicly available multimodal corpora and an in-house collection of embodied vision--language data to strengthen general visual understanding and spatial reasoning.

To curate the embodied data, we developed an automated pipeline with more than ten checks covering recording integrity, motion consistency, and annotation quality (\fig{curation}a). For each data source, we select the appropriate checks based on how the data were collected and the types of annotations available.

The pipeline first verifies that the video streams can be decoded and have consistent sampling rates. It then uses hardware timestamps to align frames from each camera with the corresponding robot states. We discard trajectories with anomalous video frames, discontinuities in joint positions, or joint-limit violations.

The pipeline segments the remaining long-horizon trajectories according to the start and end times of each subtask. For each segment, it verifies that the language instruction accurately describes the demonstrated actions. We use all segments that pass these checks to supervise continuous action prediction \mbox{(\fig{curation}b)}. For a subset of these segments, we also generate and review CoT annotations using the annotation procedure described in Section~2.2.

\begin{floatingplate}
\plate[0.91]{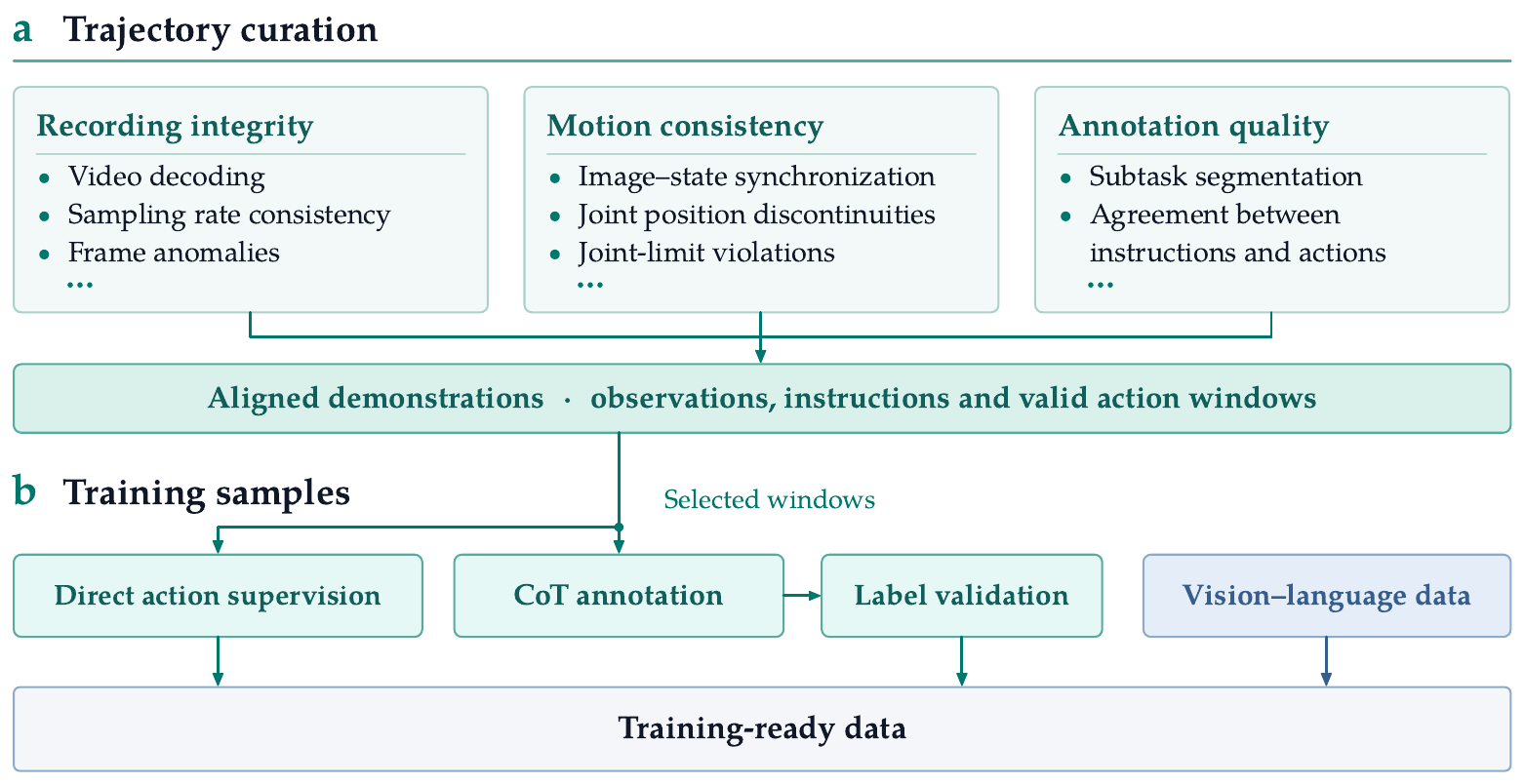}{curation}{\textbf{Curating and combining training data.} (a) The choice of automated checks depends on the collection method and annotation modality. Ellipses indicate additional checks. (b) Joint training combines these annotated segments with the remaining manipulation examples and vision--language data.}
\end{floatingplate}

\subsection{A unified action representation across embodiments}

To represent the same physical motion consistently across robots, we define a unified tool center point (TCP) frame for each robot--gripper pair. We fix its pose relative to the native end-effector frame using a common geometric convention for the origin and axes (\fig{frames}).

With the gripper unloaded and nearly closed, we place the TCP origin midway between the nominal contact points at the tips of the two finger pads. We align the positive \(X\)-axis with the gripper's approach direction and the \(Y\)-axis with the direction in which the fingers open and close. The cross product of the unit vectors along \(+X\) and \(+Y\) defines \(+Z\), completing the right-handed frame. On robots with a wrist camera, we orient \(+Y\) toward the finger that appears on the left in the wrist image. This convention keeps the relationship between image features and local motion directions consistent across robots.

At decision time \(t\), we express the predicted end-effector actions for the next \(H\) steps as translations and rotations relative to the current TCP pose. The relative pose at step \(t+k\) is
\begin{equation}
  \Delta T_{t,k}=T_t^{-1}T_{t+k},\qquad k=1,\ldots,H,
  \label{eq:tcp}
\end{equation}
where \(T_t\) denotes the TCP pose in the robot base frame at time \(t\). We keep this reference pose fixed for all \(H\) steps and update it only at the next closed-loop decision using the latest TCP pose. Under this convention, motion along the gripper's approach direction corresponds to a positive displacement along the local \(X\)-axis on every platform.

Grippers also differ in stroke length and transmission design, so the same raw command can correspond to different physical opening widths. We therefore represent gripper actions as relative changes in aperture. Predicting these changes allows the policy to adjust the aperture in response to closed-loop feedback and makes action learning less sensitive to differences in gripper range and control conventions.

\plate[0.925]{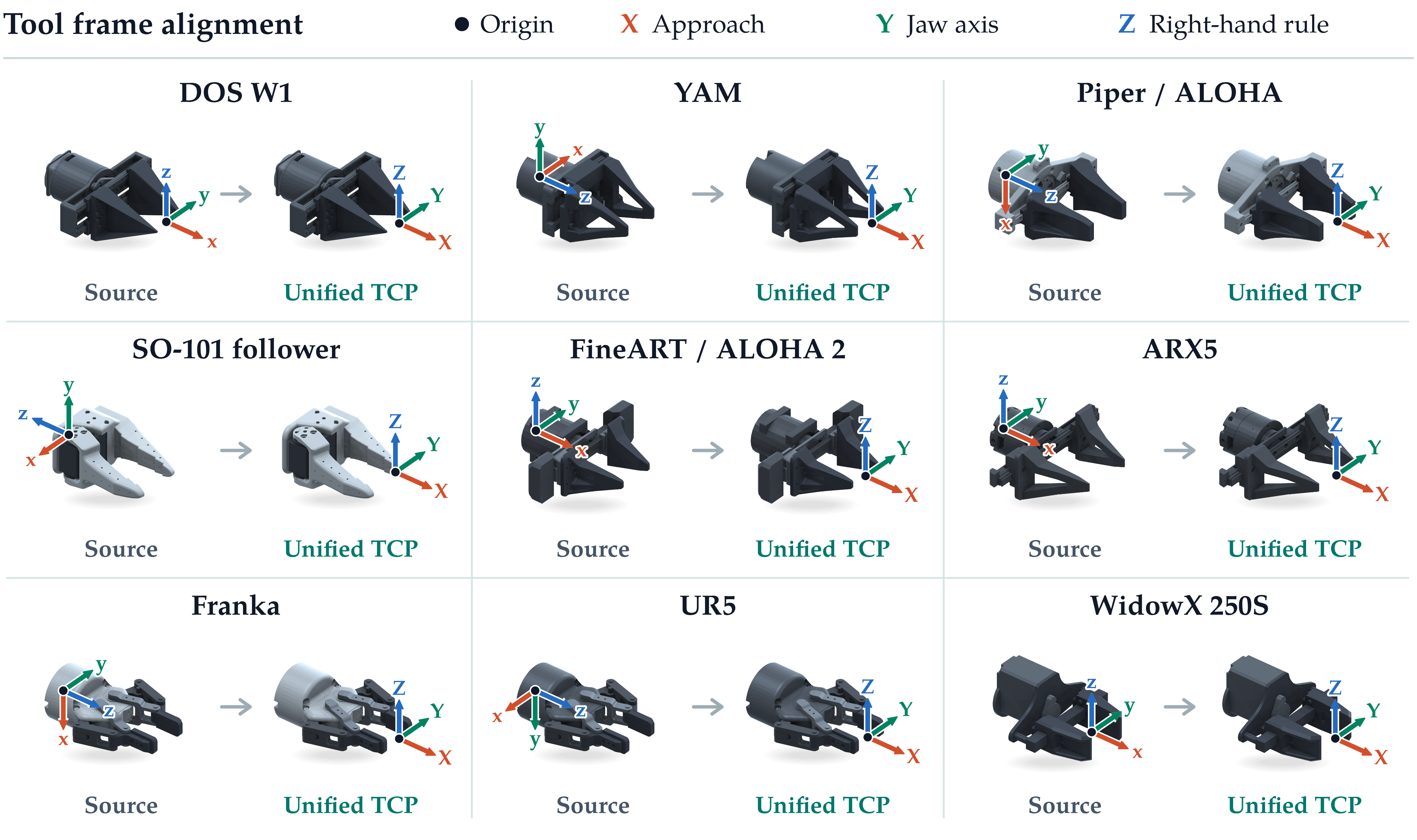}{frames}{\textbf{Tool frame alignment across nine gripper configurations.} Each pair shows the native end-effector frame (left) and the unified TCP frame (right). Black dots mark the frame origins.}

\section{Model and training}
\subsection{Model architecture and action generation}
DM1-Flash comprises a vision--language backbone with 4 billion parameters and an action expert with 800 million parameters (\fig{architecture}). The backbone encodes multimodal observations and generates a reasoning trace and an action plan. The action expert uses representations from multiple layers of the backbone to jointly predict continuous actions for both arms, the grippers, and the base.

At each decision point, we arrange past and current observations in chronological order to form a multi-view visual memory $\obs$. Each observation consists of synchronized images from multiple cameras (\fig{architecture}a).

Given $\obs$ and a language instruction $\ell$, the backbone autoregressively generates a CoT $r$ consisting of a reasoning trace (\emph{Thinking}) followed by an action plan (\emph{Answer}). We extract representations of $\obs$, $\ell$, and $r$ from multiple layers of the backbone and denote them collectively by $\ctx(\obs,\ell,r)$.

Using conditional flow matching~\cite{flow}, we train the action expert to predict a velocity field conditioned on these representations. At inference, it integrates the learned field to transform standard Gaussian noise $\eps\sim\mathcal N(0,I)$ into a sequence of continuous actions $\act_{1:H}$ for the next $H$ steps. Let $\phi$ and $\theta$ denote the parameters of the backbone and the action expert, respectively. The policy then takes the form
\begin{equation}
 r\sim p_\phi(r\mid\obs,\ell),\qquad
 \act_{1:H}=F_\theta\!\left(\eps,\ctx(\obs,\ell,r)\right).
 \label{eq:policy}
\end{equation}

\plate[0.90]{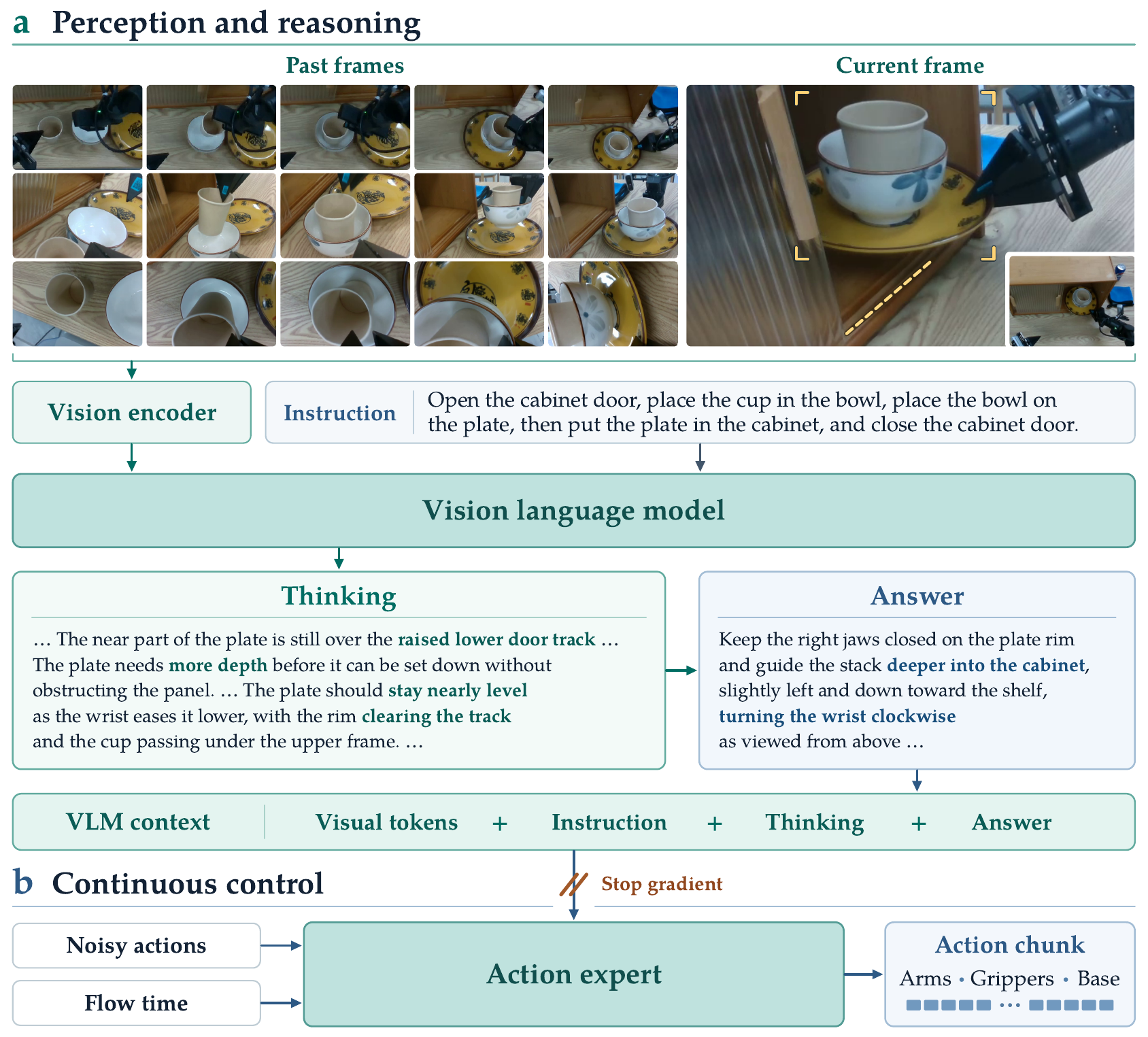}{architecture}{\textbf{DM1-Flash architecture.} (a) The five columns under \emph{Past frames} show earlier observations from a single real-world demonstration in chronological order. Each column contains synchronized images from the external, left wrist, and right wrist cameras, from top to bottom. The right panel shows the current view from the left wrist camera. The inset at the lower right shows the external view at the same instant. The \emph{Thinking} and \emph{Answer} excerpts come from the training annotation for this step. (b) The action expert uses flow matching to generate a continuous action sequence conditioned on the backbone representations.}

\begingroup
\setlength{\parskip}{3pt plus 1pt minus 1pt}
\setlength{\abovedisplayskip}{3pt plus 1pt minus 2pt}
\setlength{\belowdisplayskip}{3pt plus 1pt minus 2pt}
\subsection{Stage 1. Pretraining}
We jointly pretrain DM1-Flash on robot data from multiple sources and on multimodal corpora. Through autoregressive language modeling, the backbone learns to interpret visual and linguistic inputs, reason about manipulation tasks, and plan actions. The action expert learns to generate continuous action sequences through conditional flow matching.

\lead{Language modeling}
Let $y=(y_1,\ldots,y_L)$ denote the target token sequence for an example with text supervision. For reasoning examples, $y$ is the annotated CoT $r$. The backbone predicts each token $y_i$ given the visual memory $\obs$, the instruction $\ell$, and all preceding tokens $y_{<i}$. A binary mask $m_i\in\{0,1\}$ selects the tokens that contribute to the loss. Averaging the negative log-likelihood over these tokens gives the language modeling loss
\begin{equation}
 \lm(\phi)=-\frac{1}{\sum_{i=1}^{L}m_i}
    \sum_{i=1}^{L}m_i\log p_\phi(y_i\mid\obs,\ell,y_{<i}).
 \label{eq:lm}
\end{equation}

\lead{Conditional flow matching}
For an example with action supervision, let $\act=\act_{1:H}\in\mathbb{R}^{H\times D}$ denote the demonstrated sequence of $H$ actions, each of dimension $D$. We sample a flow time $s\in[0,1]$ and standard Gaussian noise $\eps\sim\mathcal N(0,I)$, then interpolate linearly between the actions and the noise. The interpolated sequence and the corresponding target velocity are
\begin{equation}
 \act^{(s)}=(1-s)\act+s\eps,\qquad \mathbf{u}=\eps-\act .
 \label{eq:flow}
\end{equation}
The action expert predicts the velocity at $\act^{(s)}$ given the flow time $s$ and the context supplied by the backbone. We learn the conditional velocity field $v_\theta$ by minimizing the weighted mean squared error between the predicted and target velocities,
\begin{equation}
 \cfm(\theta;\widetilde C_\phi)=
 \E_{s,\eps}\!\left[\omega(s)
 \left\|v_\theta(\act^{(s)},s,\widetilde C_\phi)-\mathbf{u}\right\|^2\right],
 \label{eq:cfm}
\end{equation}
where $\omega(s)$ weights the loss at flow time $s$ and $\widetilde C_\phi$ denotes the conditioning input to the action expert.

During both training and inference, this input encodes only the visual memory $\obs$, the instruction $\ell$, and the CoT $r$. To prevent the action loss from updating the backbone, we apply the stop-gradient operator~\cite{insulation} to the backbone representations, yielding $\widetilde C_\phi=\sg[\ctx(\obs,\ell,r)]$ (\fig{architecture}b).

At inference, the action expert starts from Gaussian noise at $s=1$ and integrates $v_\theta$ backward to $s=0$ to obtain the full action sequence. This procedure defines the mapping $F_\theta$ in Eq.~\eqref{eq:policy}.

\lead{Joint objective}
Each example contributes to the language modeling loss, the conditional flow matching loss, or both, depending on the available supervision. The joint pretraining objective is
\begin{equation}
 \mathcal{L}(\phi,\theta)=\lambda_{\mathrm{LM}}\lm(\phi)
 +\lambda_{\mathrm{CFM}}\cfm(\theta;\widetilde C_\phi),
 \label{eq:joint}
\end{equation}
where $\lambda_{\mathrm{LM}}$ and $\lambda_{\mathrm{CFM}}$ are the respective loss weights.

\subsection{Stage 2. Large-scale online training in simulation}

After pretraining, DM1-Flash can reason about the visual scene, plan its actions, and perform manipulation tasks across robot embodiments. However, pretraining relies on a fixed set of previously collected trajectories and involves no closed-loop interaction with the environment. These trajectories provide limited coverage of the new states and execution errors that arise as the policy evolves~\cite{dagger}.

To address this limitation, we designed 1,564 manipulation tasks in MuJoCo~\cite{mujoco} and Isaac Sim~\cite{isaac} (\fig{simulation}). Starting from the pretrained model, we collect rollouts in simulation and update the policy in parallel.

During each rollout, an expert policy monitors the robot's progress using object poses and contact states. If the robot stalls or deviates from the task goal, the expert takes over from the current state. From successful rollouts, we extract the expert's corrective actions and store them in a replay buffer $\mathcal{B}$ along with the corresponding histories of multi-view observations.

We draw training examples from both the continually updated replay buffer $\mathcal{B}$ and a subset $\mathcal{D}_{\mathrm{off}}$ of the offline data from Stage~1. For both sources, we use the conditional flow matching loss from pretraining. We update the action expert by minimizing
\begin{equation}
    \mathcal L_{\mathrm{sim}}(\theta) =
    \alpha\,\E_{\mathcal B}\!\left[\cfm(\theta;\widetilde C_\phi)\right] +
    (1-\alpha)\,\E_{\mathcal D_{\mathrm{off}}}\!\left[\cfm(\theta;\widetilde C_\phi)\right],
    \label{eq:online}
\end{equation}
where $\alpha\in[0,1]$ is the weight assigned to the online loss. We periodically redeploy the updated policy in simulation and collect expert corrections for the errors it makes during execution.

\par\endgroup
\plate[0.96]{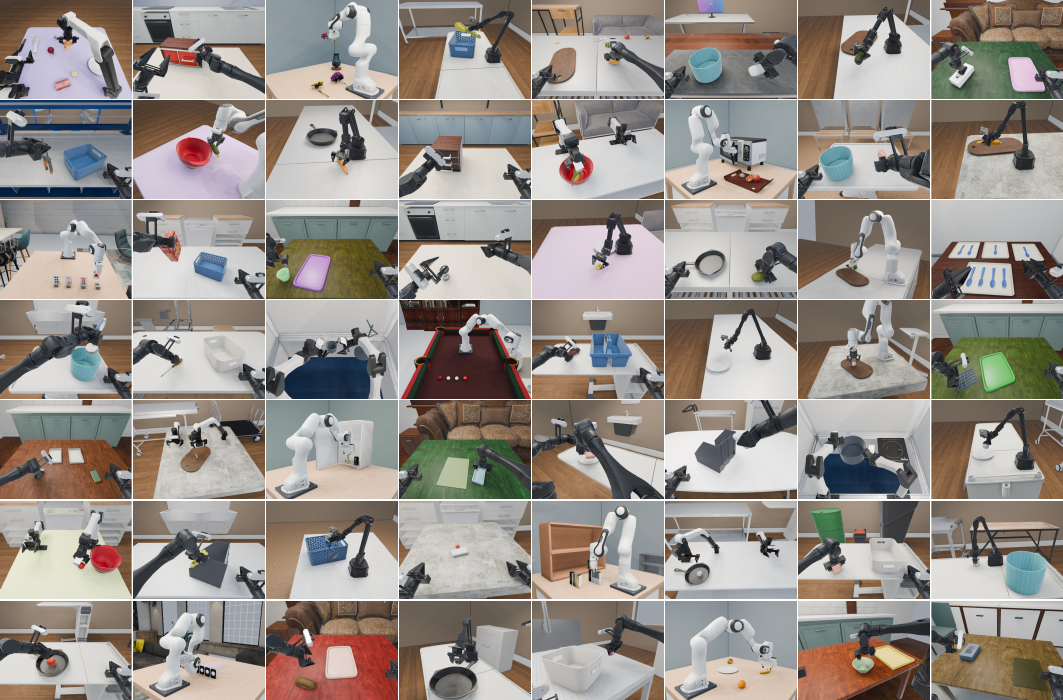}{simulation}{\textbf{Examples of online training tasks in simulation.} These 56 scenes illustrate a selection of the 1,564 manipulation tasks in MuJoCo and Isaac Sim. Single-arm and dual-arm robots perform tasks such as sorting objects, setting the table, arranging flowers, using tools, and operating a microwave.}

\section{Training and inference infrastructure}
Training examples from different sources vary widely in sequence length and computational cost. We balance the workload across GPUs to reduce idle time and pack sequences on each GPU to avoid padding. In closed-loop control, observation windows often overlap, and parts of the reasoning trace can recur. We reuse visual features for identical frames and draw on earlier traces to accelerate decoding.

\subsection{Efficient parallel training across data sources}
\lead{Building training examples on demand}
Loading past observations from multiple cameras adds substantial overhead. Observation windows at adjacent decision points often overlap, so storing each example separately would duplicate many frames. We therefore store complete trajectories with all camera views and compress each trajectory's annotations independently. At sampling time, the sample index identifies the trajectory and frame. Using the offset and length in the record index, the loader reads and decompresses only the required annotations and caches the subtask context for reuse (\fig{training}a).

\lead{Load balancing across GPUs}
In synchronous training, an equal split by sample count can leave some GPUs idle while others finish the current step. Because the action expert processes only examples with action supervision, we first distribute these examples evenly across GPUs. Keeping the global batch fixed, we then adjust the number and mix of examples on each GPU based on the token count, the number of image patches fed to the vision encoder, and the decoding time for each data source. In offline simulations, this strategy reduced the imbalance in token counts from 48.7\% to 6.1\% and in image patch counts from 54.0\% to 6.6\% compared with an even split by sample count (\fig{training}b).

\lead{Sequence packing}
Even after load balancing, sequences on each GPU vary in length. We pack them to avoid processing padding tokens~\cite{packing}. To prevent information from leaking across examples, we restrict full attention to tokens within each example. At each example boundary, we also reset the recurrent state and clear the causal convolution history. We estimate the total sequence length using the mean for each data source, with the assignment of examples to GPUs held fixed. Packing reduces this total by 45.8\% relative to padding to the longest sequence on each GPU (\fig{training}c).

\plate[1]{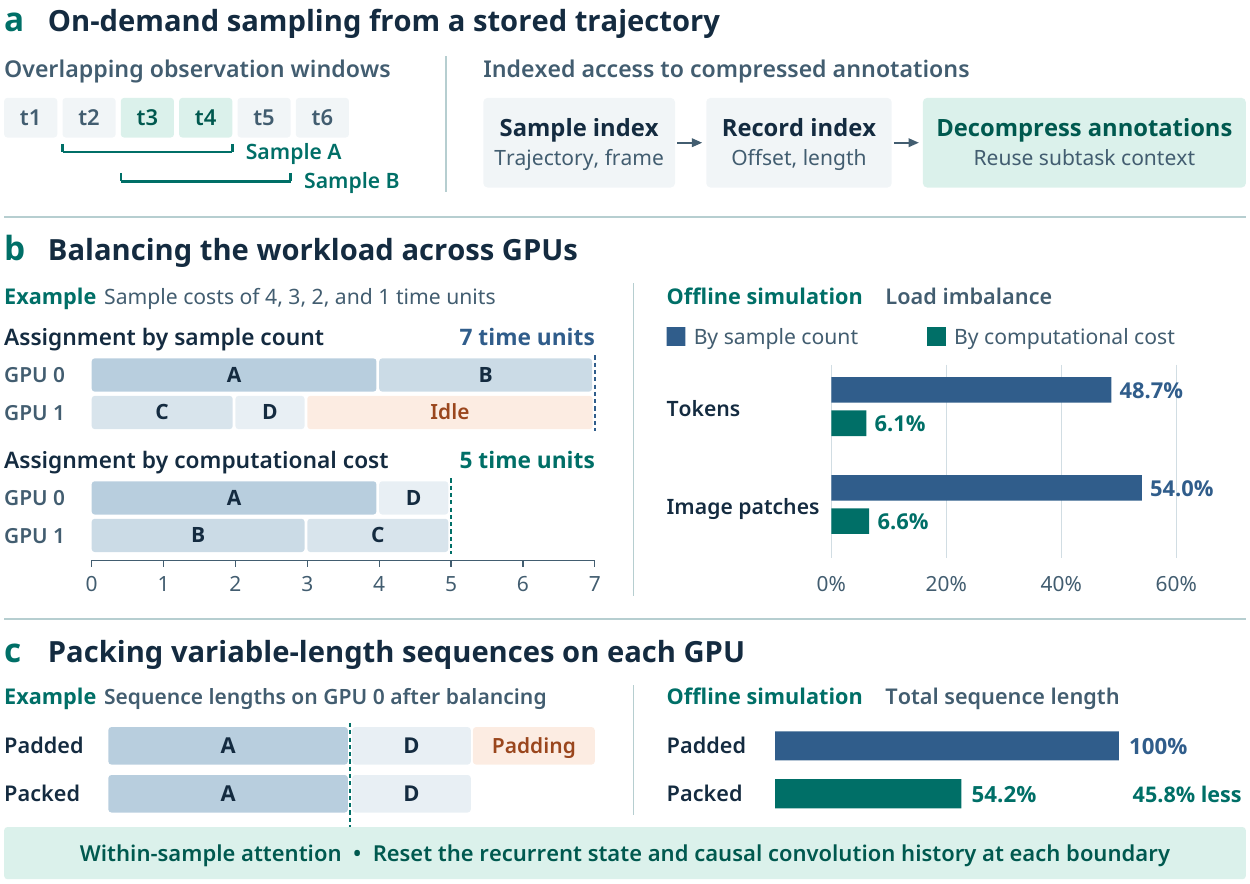}{training}{\textbf{Parallel training across data sources.} (a) Adjacent examples share frames, and the loader retrieves annotations by index. (b) Pairing high- and low-cost examples reduces GPU idle time. Imbalance is the percentage by which the maximum GPU load exceeds the mean. (c) Packing on GPU~0 after load balancing. The total padded length defines the baseline (100\%). The right panels in (b) and (c) show offline simulations. We estimate each metric per batch using per-source means, then average across batches.}

\subsection{Low-latency inference for closed-loop control}
At each decision point, the vision--language backbone encodes multi-view observations and the language instruction. In \emph{Thinking} mode, it also generates a reasoning trace and an action plan, which the action expert uses to predict a sequence of continuous actions. In \emph{Non-Thinking} mode, the expert predicts the sequence directly from the encoded observations and instruction. In both modes, the action expert reuses the backbone's key--value (KV) cache throughout the flow matching process for each decision. The robot executes the first few actions and then makes a new decision based on updated observations (\fig{inference}a).

\lead{Speculative decoding from past reasoning traces}
On a single RTX~4090, token-by-token autoregressive decoding accounts for 88.2\% of the latency per model call in \emph{Thinking} mode. Reasoning traces from consecutive decisions often contain overlapping token sequences. We exploit this overlap for speculative decoding~\cite{spec,rest}.

The inference engine searches the traces from up to six previous decisions for a sequence that matches the end of the current reasoning trace. It uses the tokens following a match as a draft continuation and adjusts the number of tokens to verify at each step based on the current context.

The backbone verifies the draft tokens in parallel using the latest observation. The engine retains the longest prefix that matches the backbone's predictions. At the first mismatch, it substitutes the backbone's prediction for the proposed token and discards the rest of the draft (\fig{inference}b). To keep the KV cache, recurrent state, and convolution history aligned with the confirmed tokens, the engine determines the accepted prefix length and updates all three in a single CUDA Graph.

In \emph{Thinking} mode, speculative decoding yielded speedups of $1.09\times$ to $1.68\times$ per model call over token-by-token decoding with the same version of the inference engine (\fig{inference}c). In all 312 steady-state replay tests, the generated tokens and predicted actions matched the baseline bit for bit.

\lead{Reusing visual features across decisions}
When the same frame appears in consecutive observation windows, the inference engine reuses its visual features instead of encoding the frame again. In \emph{Non-Thinking} mode on four RTX~4090 GPUs, the engine reused features for 24 of 26 steady-state replay requests (92.3\%, \fig{inference}d). Combining feature reuse with parallel image resizing and batched writes reduced latency per model call by approximately~8.0\%.

\lead{Multi-GPU inference}
We use sharded communication to reduce synchronization overhead in tensor-parallel inference. In \emph{Thinking} mode, we also use NVSwitch hardware multicast and streaming reads of the model weights. We compared both modes with their respective baselines on the same eight H100 GPUs. Median latency per model call fell by 40.4\% in \emph{Thinking} mode and 47.2\% in \emph{Non-Thinking} mode. In both modes, replay outputs matched those of the corresponding baseline.

\plate[1]{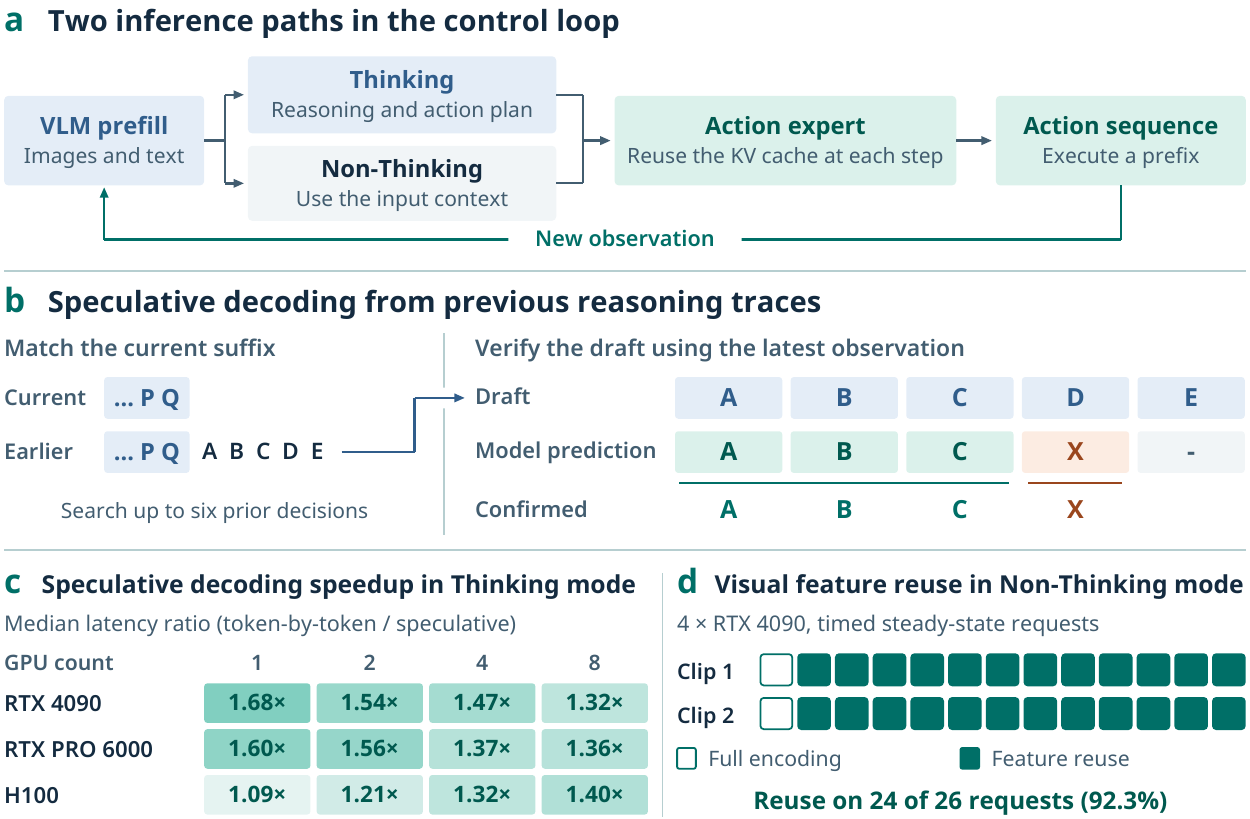}{inference}{\textbf{Reusing computation in closed-loop inference.} (a) The action expert reuses the KV cache from eight full-attention layers of the backbone to generate a 50-step action sequence in ten Euler steps. (b) The draft and the backbone's predictions agree on A, B, and C. At the first mismatch, the engine replaces D with X and discards E. (c) Speedup is the ratio of median latency per model call with token-by-token decoding to that with speculative decoding. (d) Each row shows the 13 timed requests for one video after an initial request for output validation. With two videos and a batch size of 1, we obtain 26 steady-state inputs per configuration.}

\section{Experiments and results}
\subsection{Zero-shot performance on real-world manipulation tasks}

\lead{Benchmark design and evaluation protocol}
We designed a benchmark of 178 real-world tasks to evaluate zero-shot manipulation across a range of objects, scene layouts, and language instructions. We group tasks both by the actions they require and by the conditions under which the robot must generalize (\fig{tasks}). The 18 action categories cover physical skills such as grasping, placing, pressing, stacking, wiping, and bimanual handovers. The 17 generalization conditions test how well the robot performs when target properties, scene layouts, or task requirements change. They cover object attributes, spatial relations, instruction constraints, and state tracking across steps.

We designed the 178 tasks independently of the training data and used no trajectories from these tasks to train DM1-Flash. We evaluate all models zero-shot, without task-specific demonstrations or fine-tuning. Three initial layouts per task yield 534 trials per model. Our primary metric, task success rate, is the fraction of trials in which the robot completes the entire task. To capture partial progress even on unsuccessful trials, we also report mean completion, the average task progress score across trials.
Skydive~\cite{skydive} controls the robot via keyboard shortcuts through a browser interface displaying one main and two wrist camera views, a 3D robot model, and real-time end-effector poses and gripper widths for both arms. We terminate Skydive trials after 15 minutes or 10 consecutive minutes without meaningful progress, whichever comes first. For GPT-6.3 Astra, we classify a trial as a timeout if more than 30 minutes have elapsed and the robot is still several steps from completing the task.

\plate[0.96]{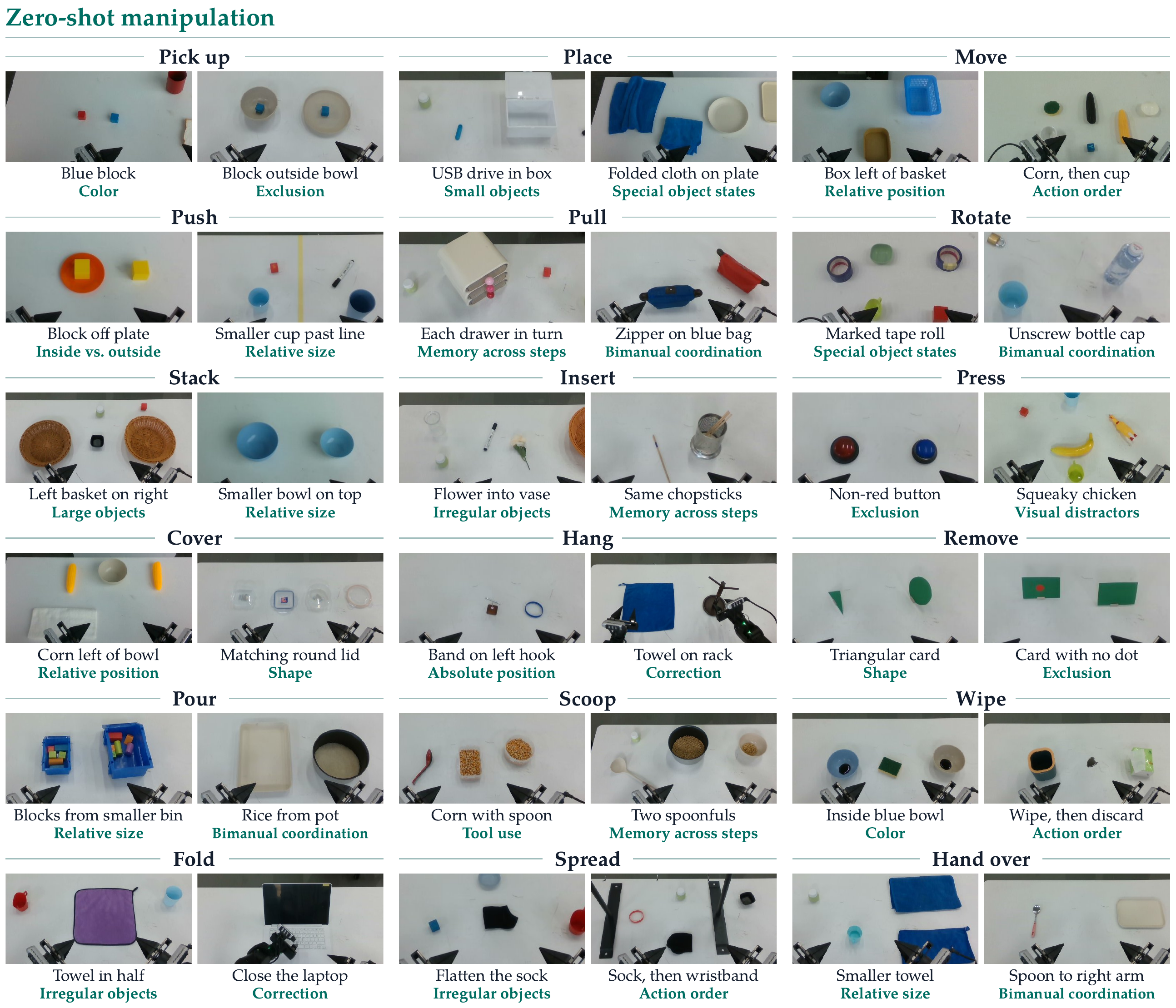}{tasks}{\textbf{Examples from the real-world benchmark.} The 36 tasks shown span all 18 action categories and 17 generalization conditions. Each pair of images shows the initial scenes for two tasks that require the same type of action under different conditions. Black text describes the goal, and green text highlights one generalization condition. A task may have multiple labels.}

\lead{Overall performance}
DM1-Flash succeeds in 336 of 534 trials (62.92\%) and achieves a mean completion of 83.15\% (\tab{main}). Its success rate exceeds that of its predecessor DM0.5~\cite{dm05} (24.16\%) by 38.76 percentage points and that of Skydive~\cite{skydive} (34.27\%) by 28.65 points. GPT-6.3 Astra~\cite{astra} leads on both metrics. Its success rate of 74.16\% is 11.24 percentage points higher than that of DM1-Flash, and its mean completion of 90.29\% is 7.14 points higher.

\begin{results}{main}{\textbf{Zero-shot manipulation performance on 178 real-world tasks.} Success rate measures the fraction of trials with full task completion. Mean completion captures average task progress across all trials. Mean time to success is computed over successful trials only.}
\begin{tabular*}{\linewidth}{@{\extracolsep{\fill}}lrrr@{}}
\toprule
Model & Success rate & Mean completion & Mean time to success (s)\\
\midrule
DM0.5 & 24.16\% & 39.06\% & 63.29\\
Skydive & 34.27\% & 57.51\% & 264.71\\
GPT-6.3 Astra & 74.16\% & 90.29\% & 1,028.37\\
\ours & 62.92\% & 83.15\% & 64.25\\
\bottomrule
\end{tabular*}
\end{results}

\newpage
\lead{Time to success and throughput}
We assess efficiency using two measures, the mean duration of successful trials and the number of tasks completed successfully per hour (\fig{efficiency}). DM1-Flash averages 64.25 seconds per successful trial, just 24.3\% of the mean time for Skydive (264.71 seconds) and 6.2\% of that for GPT-6.3 Astra (1,028.37 seconds).

When we include the time spent on failed trials, DM1-Flash completes an average of 24.86 tasks per hour. Compared with Skydive (3.94 per hour) and GPT-6.3 Astra (2.26 per hour), DM1-Flash achieves $6.3\times$ and $11.0\times$ as many successes per hour, respectively. DM1-Flash thus completes tasks substantially faster than these two models while maintaining strong zero-shot performance.

\begin{floatingplate}
\plate{10-efficiency}{efficiency}{\textbf{Execution efficiency of DM1-Flash, Skydive, and GPT-6.3 Astra.} (a) Mean execution time per successful trial. (b) Number of tasks completed successfully per hour.}
\end{floatingplate}

\lead{Performance across action categories}
\fig{actions} compares whole-task success rates by action category for DM0.5, Skydive, and DM1-Flash. DM1-Flash outperforms DM0.5 in 17 of the 18 categories. The largest gain occurs in object removal, where the success rate rises from 11.1\% to 72.2\%, an increase of 61.1 percentage points. Success rates rise by 49.2 points for pushing (from 33.3\% to 82.5\%) and by 49.1 points for stacking (from 15.8\% to 64.9\%).

DM1-Flash also achieves higher task success rates than Skydive in 16 of the 18 action categories. The largest gains are in picking up objects (44.0 percentage points), bimanual handovers (42.9 points), and stacking (38.6 points).

A bimanual handover requires precise coordination between the two grippers. Both must align with the object, and the receiving gripper must secure it before the other releases it. Across the seven handover tasks, DM1-Flash succeeds in 57.1\% of trials, compared with 14.3\% for Skydive and 9.5\% for DM0.5.

\begin{floatingplate}
\plate[0.96]{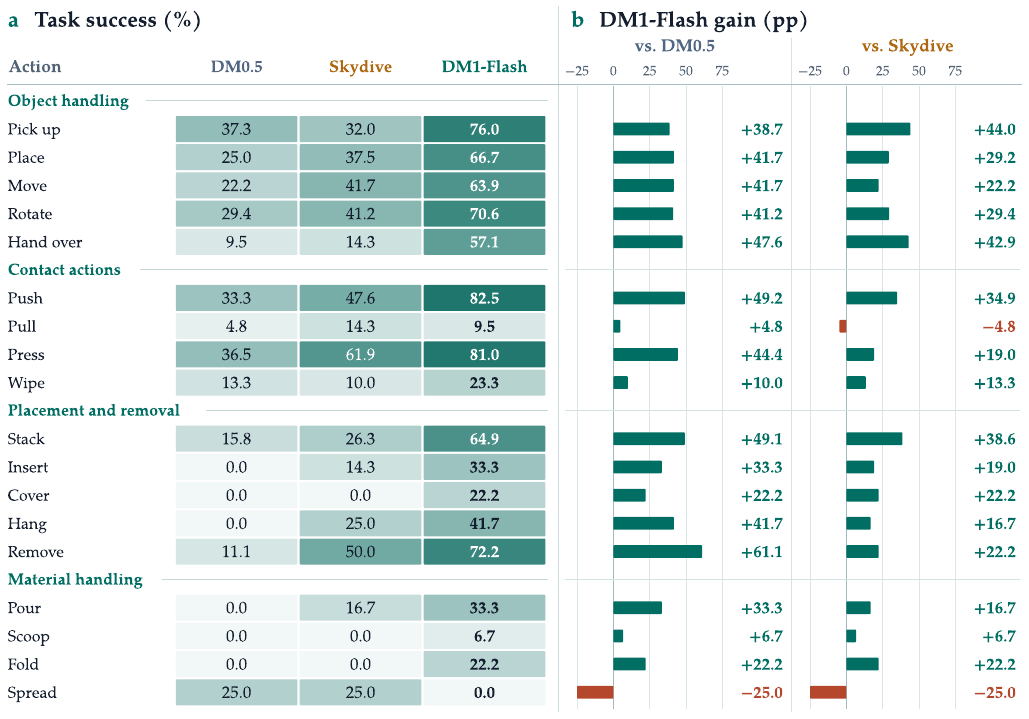}{actions}{\textbf{Whole-task success rates by action category.} (a) Success rates for the three models. (b) Changes in success rate for DM1-Flash relative to DM0.5 and Skydive, in percentage points.}
\end{floatingplate}

\lead{Generalization across task conditions}
DM1-Flash achieves higher task success rates than DM0.5 under all 17 generalization conditions, with gains of at least 30 percentage points under 12 of them (\fig{conditions}). When the instruction identifies the target by color, shape, or relative size, DM1-Flash succeeds in 74.7\%, 73.6\%, and 75.0\% of trials, respectively. Some tasks require the robot to distinguish objects of the same type by their state. For example, the robot may need to select a closed lock or an upside-down cup. On these tasks, DM1-Flash succeeds in 80.6\% of trials, compared with 22.2\% for DM0.5.

Other tasks require the robot to interpret spatial relations among objects or apply logical constraints in the instruction. DM1-Flash succeeds in 69.0\% of trials when the instruction specifies an absolute position and in 60.7\% when it specifies a position relative to another object. When the robot must distinguish objects of the same type inside a container from those outside it, success rises from 14.3\% with DM0.5 to 81.0\% with DM1-Flash.

Some instructions identify the target by exclusion. For example, the robot may be asked to press the button that is not red or to pick up the block that is not in the bowl. DM1-Flash achieves a success rate of 86.7\% on these tasks, outperforming DM0.5 by 73.3 percentage points.

Compared with Skydive, DM1-Flash performs better under 15 of the 17 conditions. Its advantage reaches 50.0 percentage points when the robot must select the target by relative size. With visual distractors, however, DM1-Flash succeeds in 59.5\% of trials, compared with 71.4\% for Skydive.

\begin{floatingplate}
\plate[0.97]{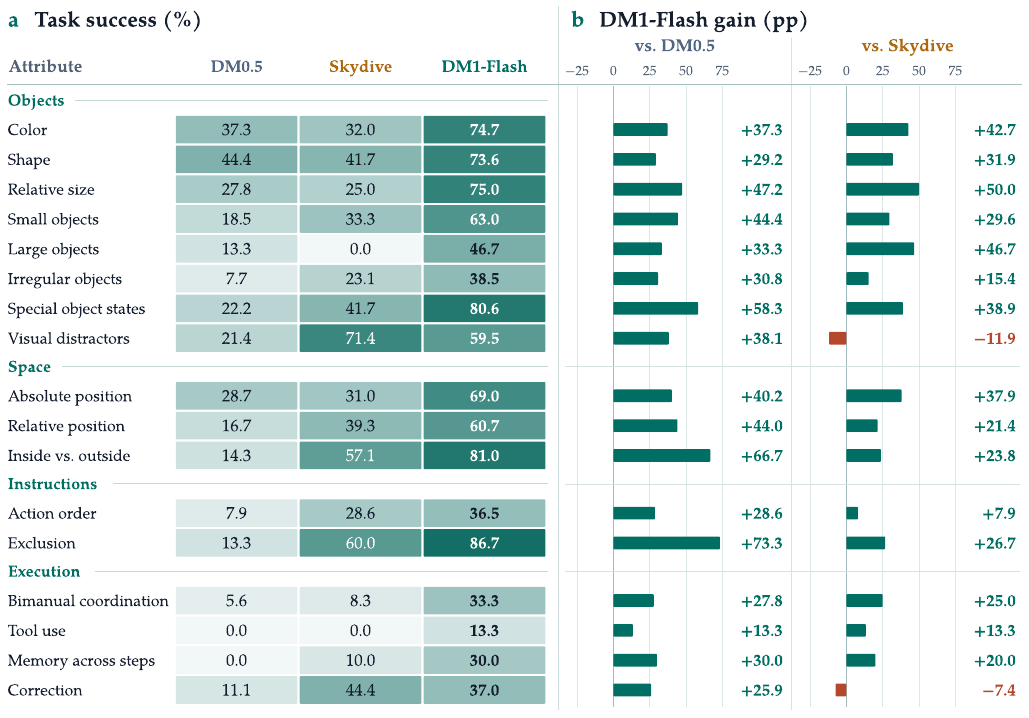}{conditions}{\textbf{Whole-task success rates by generalization condition.} (a) Success rates for DM0.5, Skydive, and DM1-Flash. (b) Changes in success rate for DM1-Flash relative to DM0.5 and Skydive, in percentage points.}
\end{floatingplate}

\clearpage
\subsection{Effect of explicit reasoning on zero-shot manipulation}

\subsubsection{Quantitative analysis}
To measure the effect of explicit reasoning, we compare two inference modes of DM1-Flash. In \emph{Thinking} mode, the vision--language backbone generates a reasoning trace and an action plan. The action expert uses both to predict continuous actions. In \emph{Non-Thinking} mode, the backbone skips CoT generation, and the action expert predicts actions directly from the contextual representations of the visual observations and the task instruction.

We run 534 trials in each mode on the same 178 real-world tasks. Switching from \emph{Non-Thinking} to \emph{Thinking} raises the task success rate from 54.87\% to 62.92\%, a gain of 8.05 percentage points. The gains span 12 of the 18 action categories and 15 of the 17 generalization conditions (\fig{ablation}).

The largest gains among action categories are for pushing (25.4 percentage points), pouring (22.2 points), and hanging (16.7 points). Success rates for bimanual handovers and pressing both rise by 14.3 points. Before the action expert generates a continuous trajectory, the model can plan the point of contact, the direction of motion, and the relative timing of the two arms' movements. We also observe lower success rates in \emph{Thinking} mode on tasks involving spreading, wiping, or pulling. These tasks require the robot to accurately track changes in object state and continuously adjust its movements during execution.

Across generalization conditions, the largest gains occur on tasks that require identifying an object's state, comparing relative sizes, excluding candidates, or remembering earlier steps (\fig{ablation}b). When the target is defined by its state, success rises from 55.6\% to 80.6\% (25.0 percentage points). When relative size determines the target, success rises from 52.8\% to 75.0\% (22.2 points). Both cases require the robot to compare similar objects and determine which one satisfies the constraints in the instruction.

For tasks involving exclusion and those requiring memory across steps, the success rate increases by 20.0 percentage points in each case. When a decision depends on earlier actions, the model can reason over past observations to track which objects it has manipulated and how much of the task it has completed. This information helps it decide what to do next.

\begin{floatingplate}
\plate[0.93]{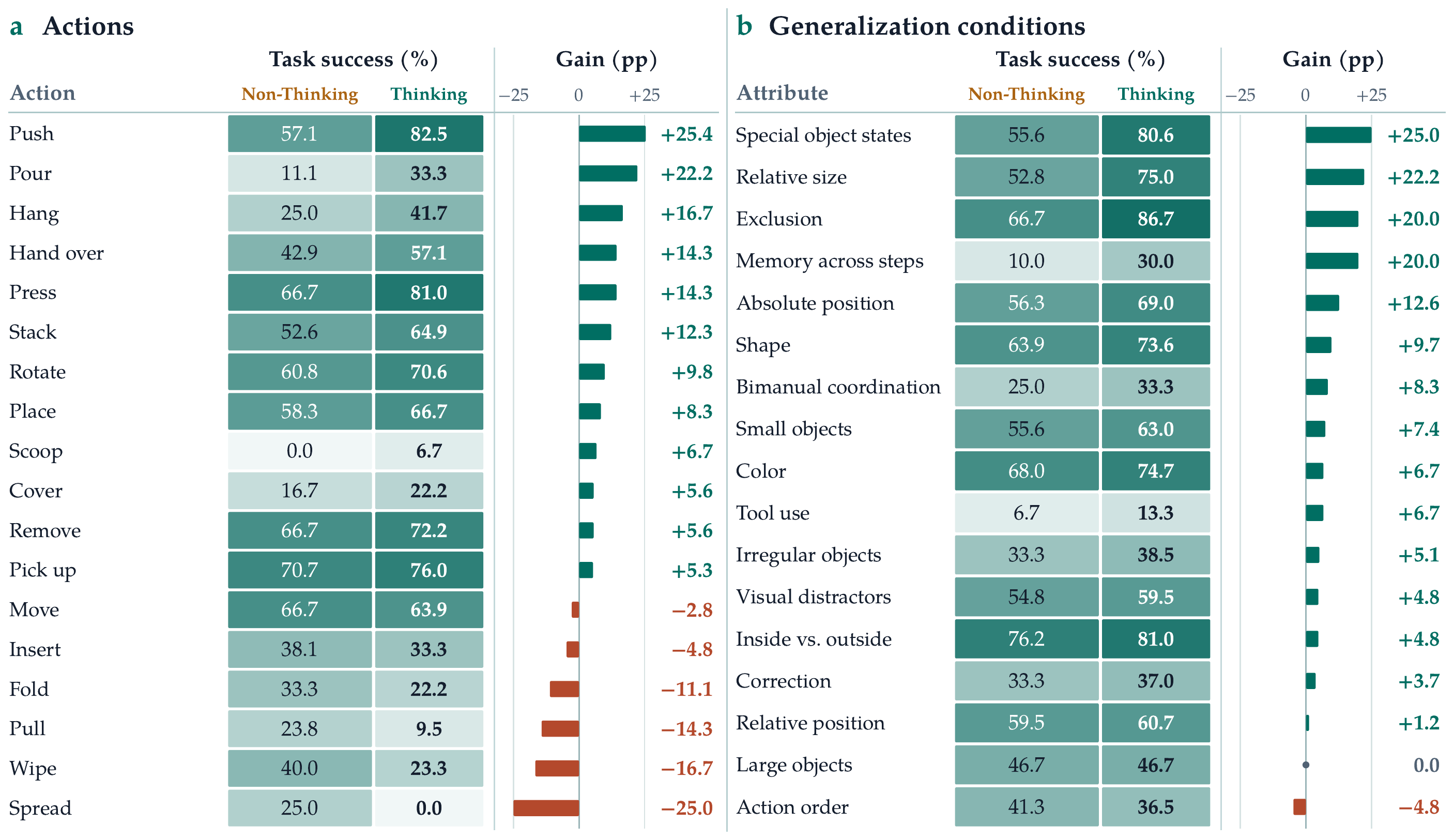}{ablation}{\textbf{Effect of explicit reasoning on DM1-Flash's task success rate.} Bars show the difference in percentage points between \emph{Thinking} and \emph{Non-Thinking} modes by (a) action category and (b) generalization condition. Green bars extend to the right for gains with reasoning and brown bars to the left for declines.}
\end{floatingplate}

\subsubsection{Case studies of reasoning in action}
Section~2.2 describes how we annotate the reasoning behind a demonstrator's actions. Here we examine four aspects of DM1-Flash's reasoning across five real-world tasks. Each row of \fig{cases} shows the robot's movements alongside the reasoning trace (\emph{Thinking}) and action plan (\emph{Answer}) that DM1-Flash generates at a single decision point during execution. Ellipses mark omissions.

\clearpage
\lead{Text recognition and task decomposition}
In \casefig{a}, the robot must spell \texttt{DM1} on the lower board, leaving correctly positioned blocks in place and moving the others to the upper board. DM1-Flash reads the labels on the lower board as \texttt{DM05} (representing DM0.5) and recognizes that \texttt{D} and \texttt{M} are already in the correct order. The right gripper moves \texttt{5} to the upper board and places \texttt{0} beside it. The positions of \texttt{D} and \texttt{M} establish the reading direction, so the model directs the gripper to place \texttt{1} immediately to the right of \texttt{M}, where \texttt{0} had been.

\refstepcounter{figure}\label{fig:cases}
\caseplate[1]{a}{14a-blocks}{\textbf{Rearranging blocks from DM05 to DM1.} The robot keeps D and M in place, removes 5 and 0 (top), and places 1 next to M (bottom).}

\lead{Mathematical reasoning and action selection}
In \casefig{b}, the robot chooses between two buttons by evaluating an equation on a board. It must press the button with a check mark if the equation is true and the button with a cross otherwise. For $1+1=9$, DM1-Flash evaluates the left-hand side as 2. Since $2\ne9$, it directs the left arm to briefly press the button on the left (top row). When the equation changes to $1\times3=3$, DM1-Flash recognizes that it is true. The model now keeps the left arm clear and directs the right gripper to align with the center of the button on the right and press down (bottom row). In each case, the reasoning trace links the result to the corresponding button. The action plan specifies which arm to use, where to make contact, and how to press.

\begin{floatingplate}
\caseplate[1]{b}{14b-equations}{\textbf{Evaluating two equations in succession.} The button positions and decision rule remain the same when the equation changes. The rightmost frame in each row shows the gripper pressing the selected button.}
\end{floatingplate}

\lead{Tracking task progress and switching targets}
In \casefig{c}, the robot receives the instruction ``First, put the blue pen into the black pen holder. Then take the other pen out of the pen holder and place it on the table.'' The instruction names only the first pen by color. Initially, the blue pen lies on the table and a green pen is in the holder. After the left gripper releases the blue pen and withdraws, DM1-Flash observes that the pen remains in the holder and concludes that the first step is complete (top row).

With both pens now in the holder, DM1-Flash interprets ``the other pen'' as referring to the green pen. Its reasoning trace identifies the exposed end of the green pen as the next grasp target. Once the wrist camera shows the green pen's pale cap between the gripper fingers, the model directs the gripper to close, lift the pen, and move slightly backward to clear both the rim and the blue pen. The robot places the green pen on the table, leaving the blue pen in the holder (bottom row).

\begin{floatingplate}
\caseplate[1]{c}{14c-pens}{\textbf{Inserting the blue pen and retrieving ``the other pen.''} The robot places the blue pen in the holder and withdraws its gripper (top), then removes the green pen and places it on the table (bottom).}
\end{floatingplate}

\clearpage
\lead{Error correction and anticipation}
The training annotation in \fig{annotations}c links a missed grasp to the position of the fingertips relative to the eraser. In \casefig{d}, DM1-Flash uses the same visual cue to decide where and when to close the gripper. In the first task (top), the pink cup remains on the table as the left gripper rises. From earlier wrist camera images, DM1-Flash infers that both fingers closed inside the cup without gripping its wall. The model directs the gripper to lift clear of the cup, open, and descend over the right side of the rim. With one finger inside the cup and the other outside, the gripper closes on the wall and lifts the cup. In the second task (bottom), DM1-Flash recognizes the risk of a missed grasp before the fingers close. The red block appears roughly centered between the fingers in the overhead view from the right wrist, but the side view from the left wrist shows that the fingertips are still above the top of the block. The model therefore directs the right gripper to descend with its fingers open until they flank the block. The gripper then closes and lifts the block above the rim of the basket.

\caseplate[1]{d}{14d-grasps}{\textbf{Error correction and anticipation.} The left gripper repositions its fingers to grasp the wall of the pink cup after a failed attempt (top). The right gripper descends farther before closing on the red block (bottom). The first two images in the bottom row show simultaneous views from the two wrist cameras. The yellow marker indicates the gap between the fingertips and the top of the block.}

\subsection{Zero-shot manipulation across robot embodiments}

\subsubsection{Quantitative analysis}
The unified action representation allows DM1-Flash to learn manipulation skills jointly across robot embodiments. To evaluate how well these skills transfer across robot embodiments and operating environments, we deploy DM1-Flash on eight robot configurations without platform-specific fine-tuning (\fig{platforms}). 
We evaluate each robot configuration on the same subset of 78 benchmark tasks covering grasping, placement, stacking, and multistep manipulation.

DOS~W1, ALOHA, and Franka are represented in our training data. For Dual~ARX5, Dual~PiperX, YAM, and the single-arm SO-101, we used only a small amount of publicly available data from similar platforms. Across these four platforms, our evaluation setups differ from those used to collect the public data in terms of physical environment, workspace layout, camera placement, and camera hardware. The eighth configuration pairs an SO-101 with a NexArm, a combination absent from the training data.

\begin{floatingplate}
\plate[0.95]{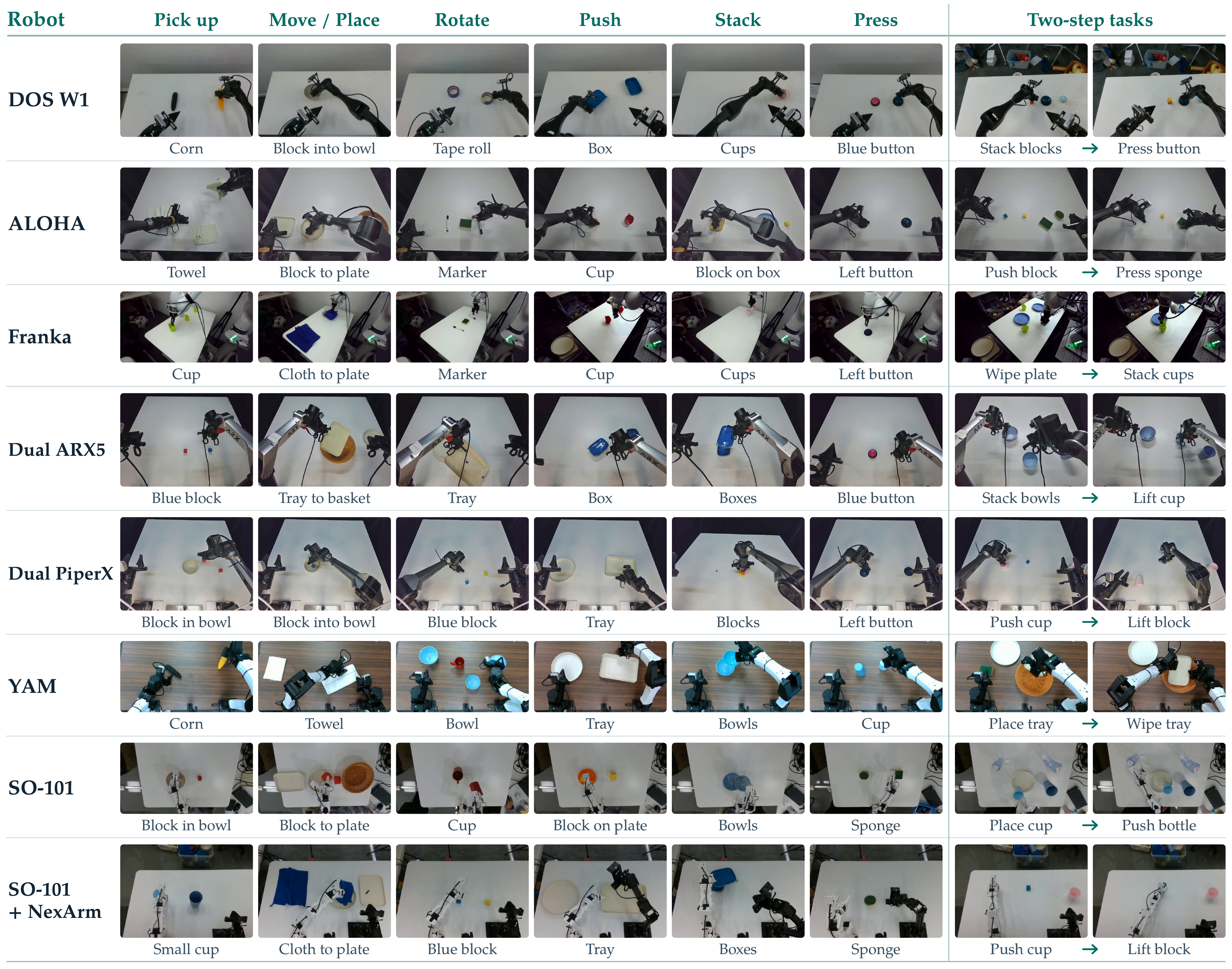}{platforms}{\textbf{Real-world manipulation on eight robot configurations.} Each row corresponds to one configuration. The first six columns group examples by action type, and the two frames in the rightmost column show two steps from a single trial in chronological order.}
\end{floatingplate}

DM1-Flash achieves a success rate of 88.46\% on DOS~W1, up 34.62 percentage points from DM0.5 (\tab{transfer}). It reaches 48.72\% on ALOHA~\cite{aloha} (up 26.92 points) and 69.23\% on Franka (up 34.62 points).

DM1-Flash also succeeds on platforms where DM0.5 completes none of the evaluation tasks. Among bimanual systems, its success rate is 47.44\% on Dual~ARX5, 33.33\% on Dual~PiperX, and 60.26\% on YAM. On the single-arm SO-101~\cite{soarm}, it achieves 38.46\%. Despite differences in mechanical design and low-level control interfaces, DM1-Flash can translate the same task goal into trajectories suited to each robot. These results illustrate how joint pretraining across embodiments supports skill transfer.

\begin{floatingresults}{transfer}{\textbf{Zero-shot manipulation across eight robot configurations.}
Success rate measures the fraction of trials with full task completion. Mean completion captures average task progress across all trials, including unsuccessful ones.}
\renewcommand{\arraystretch}{1.05}
\setlength{\tabcolsep}{3pt}
\begin{tabular*}{\linewidth}{@{\extracolsep{\fill}}lrrrr@{}}
\toprule
Robot platform & DM0.5 & DM1-Flash & Success rate & DM1-Flash\\
& Success rate (\%) & Success rate (\%) & gain (pp) & Mean completion (\%)\\
\midrule
DOS~W1 & 53.85 & 88.46 & 34.62 & 92.83\\
ALOHA & 21.79 & 48.72 & 26.92 & 71.94\\
Franka & 34.62 & 69.23 & 34.62 & 84.58\\
Dual ARX5 & 0.00 & 47.44 & 47.44 & 66.82\\
Dual PiperX & 0.00 & 33.33 & 33.33 & 62.68\\
YAM & 0.00 & 60.26 & 60.26 & 77.85\\
SO-101 (single arm) & 0.00 & 38.46 & 38.46 & 58.40\\
SO-101 + NexArm & 0.00 & 23.08 & 23.08 & 49.49\\
\bottomrule
\end{tabular*}
\end{floatingresults}

\clearpage
\subsubsection{Case study: a custom-built heterogeneous bimanual robot}
To evaluate generalization to a novel robot morphology, we built a heterogeneous bimanual robot with an SO-101 on the left and a NexArm on the right. No heterogeneous bimanual robots were present in DM1-Flash's training data. The two arms differ substantially in link dimensions, kinematics, joint ranges, and reachable workspaces. The relative positions and orientations of their mounts impose additional constraints on how the arms can move within their shared workspace. We deployed DM1-Flash directly on this platform without collecting additional training data or fine-tuning the model.

On this heterogeneous bimanual platform, DM1-Flash achieves a zero-shot success rate of 23.08\% and a mean completion of 49.49\% (\tab{transfer}). The model performs a range of manipulation tasks, including grasping, pushing, and multistep operations. \fig{drawer} illustrates how it transitions from single-arm manipulation to coordinated bimanual execution.

\plate[1]{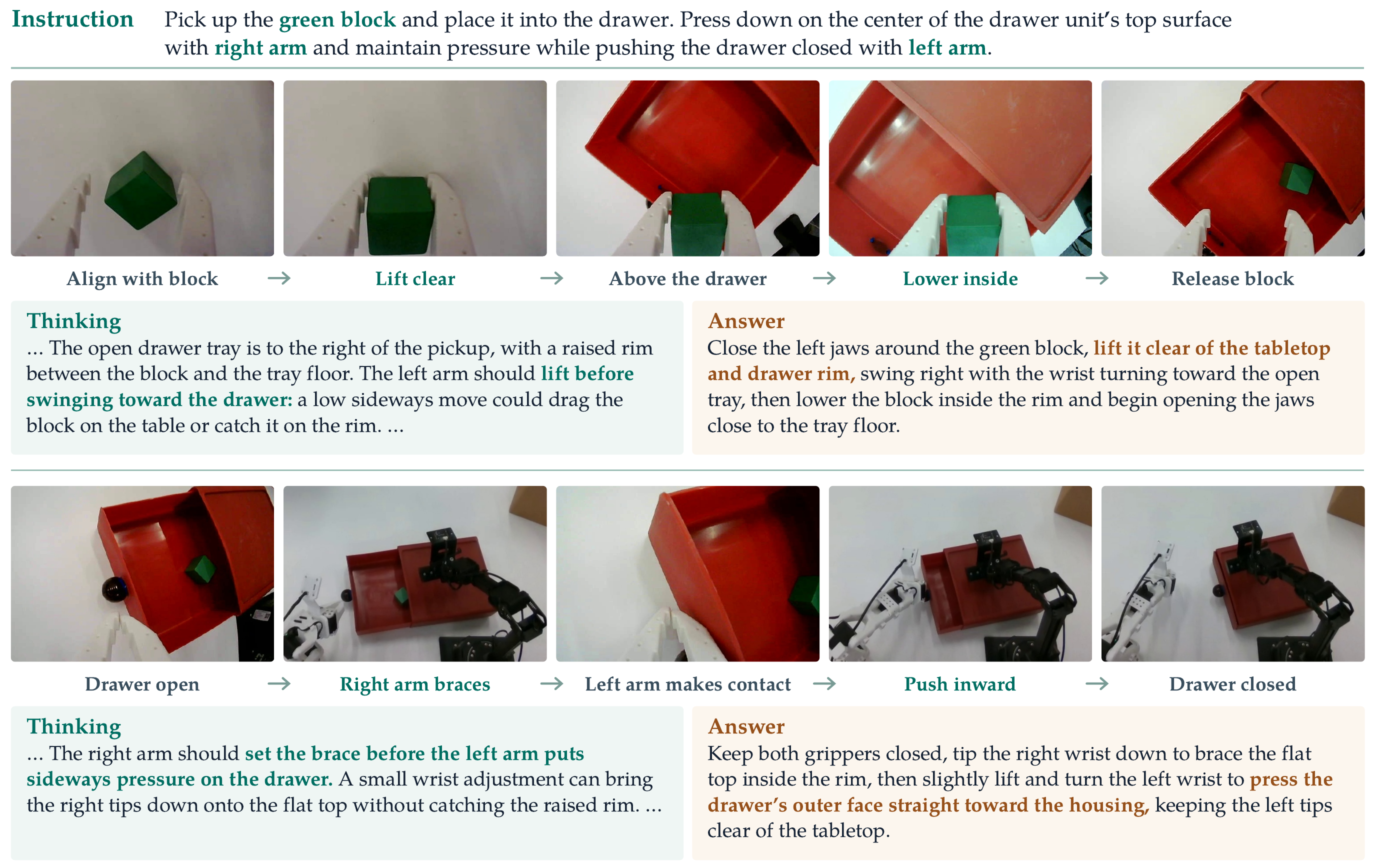}{drawer}{\textbf{Placing a green block in a drawer and closing the drawer.} The left arm places the block in the drawer (top), and both arms cooperate to close it (bottom). The excerpts show the reasoning trace and action plan at decision steps 3 (top) and 7 (bottom).}

In \fig{drawer}, the robot first uses the left SO-101 to place a green block in an open drawer. In its reasoning trace, DM1-Flash anticipates that moving the block sideways just above the tabletop could cause it to scrape the tabletop or catch on the drawer rim. To avoid this collision, the SO-101 lifts the grasped block above the edge before moving it to the right. It then lowers the block into the drawer and releases it near the bottom.

To close the drawer, DM1-Flash coordinates the movements of both arms (\fig{drawer}, bottom row). Its reasoning trace describes how the right arm braces the cabinet before the left begins to push. The NexArm tilts its wrist downward to clear the raised rim on top of the cabinet and presses against the flat surface inside the rim. While the NexArm maintains pressure, the left SO-101 raises its wrist slightly to clear the tabletop, places its closed gripper against the drawer front, and pushes the drawer inward along its rails.

This example illustrates how high-level planning and low-level control work together on a new robot configuration. During \emph{Thinking}, DM1-Flash reasons about the geometry of the scene to determine how to move the block over the drawer rim and position the grippers for coordinated manipulation. The unified action representation expresses each arm's relative motion in its own tool center point (TCP) frame, giving the same action a consistent geometric meaning across robots. DM1-Flash coordinates the SO-101 and NexArm in this task without prior training on this pairing.

\newpage
\subsection{Vision--language understanding and spatial reasoning}
We evaluate DM1-Flash in a zero-shot setting on 13 public benchmarks spanning four capability categories: referring, pointing and affordances, spatial localization and placement, 3D spatial reasoning, and general vision and embodied QA. We compare DM1-Flash with two embodied models and three frontier API models (\tab{vision}).
\begin{floatingresults}{vision}{\textbf{Zero-shot visual understanding and spatial reasoning.} Scores (0--100, higher is better).}
\par\begingroup\small
\definecolor{visTeal}{HTML}{06665E}
\definecolor{visMuted}{HTML}{455761}
\newcommand{\visHead}[1]{{\sffamily\footnotesize\bfseries #1}}
\newcommand{\visName}[1]{{\sffamily\fontsize{7.3}{8.5}\selectfont\bfseries #1}}
\newcommand{\visSub}[1]{{\sffamily\fontsize{6.7}{8}\selectfont\color{visMuted}#1}}
\newcommand{\visBlock}[1]{\addlinespace[3pt]\multicolumn{7}{@{}l}{\color{visTeal}\sffamily\footnotesize\bfseries #1}\\[1pt]}
\newcommand{\visDM}[1]{\textcolor{visTeal}{#1}}
\setlength{\tabcolsep}{1.8pt}
\renewcommand{\arraystretch}{1.05}
\par\noindent\begin{tabular*}{\linewidth}{@{\extracolsep{\fill}}lcccccc@{}}
\toprule
 & \multicolumn{3}{c}{\visHead{Embodied models}}
 & \multicolumn{3}{c@{}}{\visHead{Frontier API models}}\\
\cmidrule(lr){2-4}\cmidrule(l){5-7}
\visHead{Benchmark} & \visDM{\visName{DM1-Flash}} & \visName{PhysBrain 1.5} & \visName{Hy-E-VLM-1.0} & \visName{Claude Fable 5.2} & \visName{GPT-6.3 Astra} & \visName{Gemini 4 Neon}\\[-1pt]
 & \visSub{5B} & \visSub{8B} & \visSub{30B-A3B} & \visSub{High} & \visSub{High} & \visSub{High}\\
\midrule
\visBlock{Referring, pointing and affordances}
RoboRefIt~\cite{roborefit} & \visDM{\textbf{93.33}} & 89.60 & 88.20 & 68.90 & 91.05 & 95.37\\
RoboAfford~\cite{roboafford} & \visDM{\textbf{88.58}} & 80.40 & 71.50 & 72.75 & 92.91 & 96.52\\
ShareRobot-Traj~\cite{sharerobot} & \visDM{82.32} & \textbf{84.90} & 76.70 & 58.93 & 83.84 & 81.27\\
VABench-Point~\cite{vabench} & \visDM{63.67} & \textbf{65.20} & 59.70 & 70.00 & 67.67 & 73.00\\
PointBench~\cite{pointbench} & \visDM{60.98} & 64.30 & \textbf{71.70} & 62.69 & 75.03 & 73.43\\
\visBlock{Spatial localization and placement}
Where2Place~\cite{robopoint} & \visDM{\textbf{82.15}} & 72.10 & 65.00 & 85.13 & 86.74 & 92.53\\
PIOBench~\cite{pio} & \visDM{\textbf{77.43}} & 68.30 & 65.30 & 55.46 & 89.30 & 92.65\\
RoboSpatial-Home~\cite{robospatial} & \visDM{\textbf{76.26}} & 73.90 & 69.40 & 66.63 & 80.68 & 84.60\\
RefSpatial~\cite{roborefer} & \visDM{\textbf{64.10}} & 50.90 & 53.40 & 81.04 & 87.21 & 92.42\\
\visBlock{3D spatial reasoning}
MindCube~\cite{mindcube} & \visDM{85.05} & \textbf{86.20} & 70.00 & 84.19 & 94.48 & 95.90\\
\visBlock{General vision and embodied QA}
CV-Bench~\cite{cambrian} & \visDM{87.41} & \textbf{90.00} & 89.70 & 90.56 & 92.87 & 94.20\\
BLINK~\cite{blink} & \visDM{85.79} & \textbf{87.90} & 87.30 & 48.06 & 93.80 & 66.67\\
ERQA~\cite{gemini} & \visDM{46.00} & 52.80 & \textbf{60.80} & 67.25 & 83.25 & 88.00\\
\midrule
\textbf{Mean} & \visDM{\textbf{76.39}} & 74.35 & 71.44 & 70.12 & 86.06 & 86.66\\
\bottomrule
\end{tabular*}\par
\vspace{3pt}
{\footnotesize\raggedright
\textbf{Bold} marks the highest score among the three embodied models. Each benchmark contributes equally to the mean.\par
Scores for PhysBrain~\cite{physbrain} and Hy-E-VLM~\cite{hy} are from their respective reports.\par}
\endgroup
\end{floatingresults}

\lead{Comparison with other embodied models}
DM1-Flash achieves the highest mean score among the three embodied models across 13 benchmarks (\tab{vision}), scoring 76.39 compared with 74.35 for PhysBrain 1.5-8B and 71.44 for Hy-E-VLM-1.0. It ranks first on six benchmarks, including RoboRefIt, RoboAfford, and all four spatial localization and placement benchmarks. On the latter four, DM1-Flash outperforms PhysBrain by an average of 8.69 points. These results demonstrate that a compact robot foundation model can combine dexterous manipulation with strong visual grounding and spatial reasoning.

\lead{Comparison with frontier API models}
DM1-Flash outperforms Claude Fable 5.2 (70.12) on average, while trailing GPT-6.3 Astra (86.06) and Gemini 4 Neon (86.66). On RoboRefIt and ShareRobot-Traj, DM1-Flash performs comparably to both frontier models. The largest gaps occur in embodied question answering (ERQA) and spatial referring (RefSpatial). Together, these two benchmarks account for roughly half of the overall score gap between DM1-Flash and each of the two models.

\newpage
\subsection{Public robotics benchmarks}

We evaluate DM1-Flash on one real-world manipulation
benchmark (RoboChallenge Zero) and three simulation
benchmarks (LIBERO-PRO, RoboLab, and RoboDojo-Sim).
All four evaluations use the same model, with no
additional fine-tuning for individual benchmarks, tasks,
or robot configurations.

\subsubsection{Real-world evaluation}
\plate[0.89]{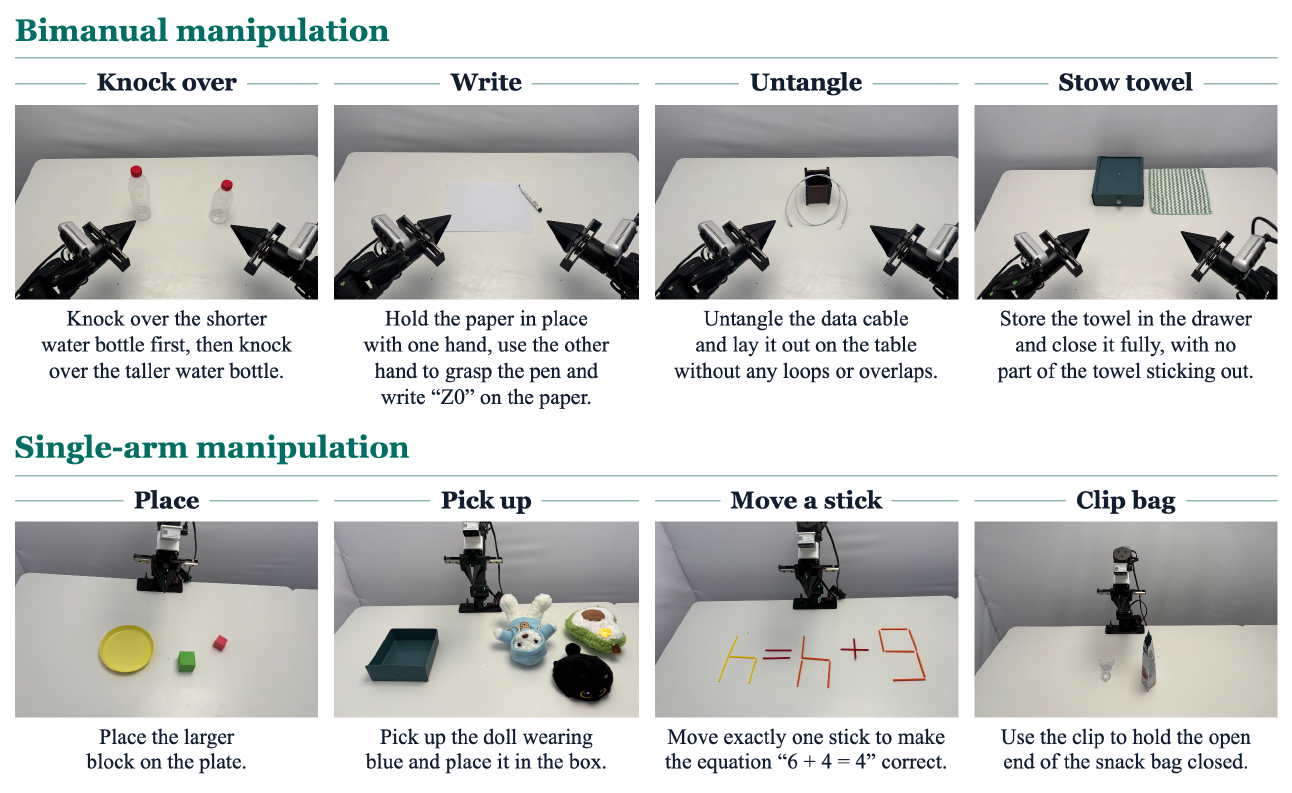}{rc}{\textbf{Eight real-world manipulation tasks in RoboChallenge Zero.} The top row shows the bimanual tasks and the bottom row shows the single-arm tasks.}

RoboChallenge Zero~\cite{challenge} evaluates real-world manipulation without task demonstrations. We run five independent trials for each of four bimanual and four single-arm tasks. \fig{rc} shows the initial scene and language instruction for each task.

\begin{results}{challenge}{\textbf{Real-world manipulation on RoboChallenge Zero.} }
\begin{tabular*}{\linewidth}{@{\extracolsep{\fill}}lrrr@{}}
\toprule
Model & Success rate (\%) & Progress score (points) & Mean time per trial (s) \\
\midrule
GPT-6.3 Astra & 70.00 & 37.50 & 754.35\\
Gemini 4 Neon & 62.50 & 38.50 & 1,373.66\\
Claude Opus 5.6 & 55.00 & 34.375 & 1,085.68\\
GPT-6.2 Astra & 55.00 & 31.625 & 370.95\\
GPT-6 Astra & 50.00 & 30.125 & 673.59\\
Claude Fable 5.2 & 50.00 & 28.00 & 1,000.05\\
\ours & \textbf{35.00} & \textbf{22.50} & \textbf{166.13}\\
Claude Opus 5.5 & 32.50 & 19.625 & 1,212.26\\
Qwen4-Max & 22.50 & 13.00 & 2,088.20\\
Kimi K3.1 Pro & 12.50 & 10.375 & 1,259.48\\
GLM-5.4 & 7.50 & 5.50 & 2,997.44\\
DeepSeek V4.1 Flash & 5.00 & 4.75 & 2,284.22\\
\bottomrule
\end{tabular*}
\end{results}

\clearpage
\begin{floatingplate}
\plate[1]{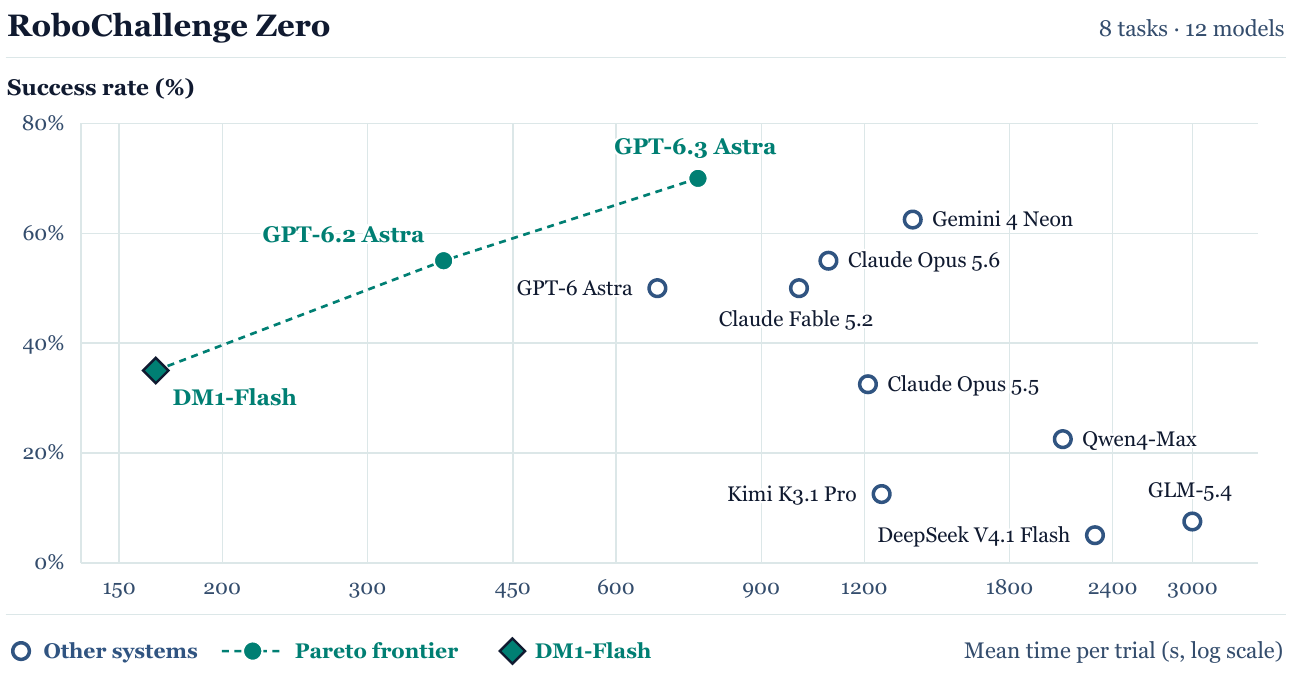}{frontier}{\textbf{Success rate versus mean time per trial on RoboChallenge Zero.} The horizontal axis shows time in seconds on a logarithmic scale. Points nearer the upper left indicate higher success rates and shorter trials. The dashed line marks the Pareto frontier.}
\end{floatingplate}

On RoboChallenge Zero, DM1-Flash achieves a success rate of 35.00\% and a progress score of 22.50, with the shortest mean trial duration (166.13~s) among the twelve models in \tab{challenge} (see \fig{frontier}). GPT-6.3 Astra (70.00\%) and GPT-6.2 Astra (55.00\%) achieve higher success rates than DM1-Flash. However, DM1-Flash's mean trial duration is 77.98\% shorter than that of GPT-6.3 Astra and 55.21\% shorter than that of GPT-6.2 Astra.

DM1-Flash outperforms Claude Opus 5.5, Qwen4-Max, Kimi K3.1 Pro, GLM-5.4, and DeepSeek V4.1 Flash across all three metrics. Among these five models, Claude Opus 5.5 achieves the highest success rate and progress score. DM1-Flash leads Claude Opus 5.5 by 2.50 percentage points in success rate and 2.875 points in progress score, and its mean trial duration is 86.30\% shorter.

\subsubsection{Simulation}
\lead{LIBERO-PRO}
LIBERO-PRO~\cite{liberopro} evaluates policy robustness by varying object attributes, spatial layouts, instruction wording, task goals, and environmental conditions. We evaluate all 40 tasks across four suites, running 50 episodes per task for each of the five perturbation types, for a total of 10,000 episodes. DM1-Flash achieves an overall success rate of 75.14\%, outperforming policies trained specifically for LIBERO~\cite{libero} (\tab{libero}). Its success rate is 2.14 percentage points higher than that of RageVLA n1~\cite{ragevla} and 21.94 percentage points higher than that of $\pi_{0.5}$~\cite{pi05}.

\lead{RoboLab}
RoboLab~\cite{robolab} varies object layouts and instructions across 120 tasks to evaluate a policy's ability to identify target objects and satisfy task-specific manipulation constraints. Under RoboLab's official standard evaluation protocol, DM1-Flash achieves the highest success rate (61.25\%) among the models listed in \tab{robolab}, outperforming TG-WGI-RSI and FLUX-mimic-x by 0.25 and 6.65 percentage points, respectively.

\par\begingroup\renewcommand{\arraystretch}{1.035}
\noindent\begin{minipage}[t]{0.476\linewidth}
\captionsetup{type=table}
\caption{\textbf{LIBERO-PRO.} Overall success rate.}\label{tab:libero}
\centering\small\arrayrulecolor{Rule}
\begin{tabular*}{\linewidth}{@{\extracolsep{\fill}}lr@{}}
\toprule
Model & Success rate\\
\midrule
\ours & \textbf{75.14\%}\\
RageVLA n1~\cite{ragevla} & 73.00\%\\
GeoMerge-OPD~\cite{geo} & 67.30\%\\
AT-RoPE~\cite{atrope} & 59.40\%\\
PreWAM~\cite{prewam} & 58.70\%\\
SafeRobo CPT~\cite{saferobo} & 57.11\%\\
OpenWAM-$\alpha$~\cite{openwam,prismwam} & 55.71\%\\
Faster-WAM~\cite{prewam,fasterwam} & 54.50\%\\
$\pi_{0.5}$~\cite{liberopro,pi05} & 53.20\%\\
\bottomrule
\end{tabular*}
\end{minipage}\hfill
\begin{minipage}[t]{0.476\linewidth}
\captionsetup{type=table}
\caption{\textbf{RoboLab.} Robot foundation models.}\label{tab:robolab}
\centering\small\arrayrulecolor{Rule}
\begin{tabular*}{\linewidth}{@{\extracolsep{\fill}}lr@{}}
\toprule
Model & Success rate\\
\midrule
\ours & \textbf{61.25\%}\\
TG-WGI-RSI~\cite{robolab} & 61.00\%\\
FLUX-mimic-x~\cite{robolab} & 54.60\%\\
Lakeside~\cite{robolab} & 51.00\%\\
Cosmos3-Nano-Policy~\cite{cosmos3} & 36.80\%\\
$\pi_{0.5}$~\cite{pi05} & 28.00\%\\
DreamZero~\cite{dreamzero} & 25.70\%\\
$\pi_{0}$-FAST~\cite{fast} & 15.50\%\\
GR00T N1.6~\cite{groot} & 7.20\%\\
\bottomrule
\end{tabular*}
\end{minipage}\par\endgroup

\bigskip

\lead{RoboDojo-Sim}
RoboDojo-Sim~\cite{dojo} comprises 42 tasks grouped into five capability dimensions (Generalization, Precision, Long-Horizon, Memory, and Open). We report results separately for models evaluated with and without benchmark-specific fine-tuning (\tab{dojo}).
DM1-Flash achieves a mean score of 44.41 and a mean success rate of 35.03\%. Among the models in \tab{dojo} evaluated without benchmark-specific fine-tuning, only Claude Fable 5.2 achieves a higher mean score (64.90). DM1-Flash outperforms GPT-6 Astra on both metrics across all five dimensions, with average margins of 15.44 points in score and 12.55 percentage points in success rate. The largest gap in success rate occurs on Precision tasks (25.33\% vs.\ 4.00\%).

\medskip
\par\noindent\begin{minipage}{\linewidth}\captionsetup{type=table}
\centering
\caption{\textbf{Results on RoboDojo-Sim.}
Each entry reports Score / SR (\%), where Score measures task progress and SR denotes the success rate.
Average is the unweighted mean across the five dimensions. Dashes indicate unreported values.}
\label{tab:dojo}

\definecolor{DojoTeal}{HTML}{00675D}
\definecolor{DojoMint}{HTML}{CDE7E2}
\definecolor{DojoGray}{HTML}{E6EAEB}
\definecolor{DojoDark}{HTML}{26383A}
\definecolor{DojoSep}{HTML}{647472}
\setlength{\tabcolsep}{4.5pt}
\renewcommand{\arraystretch}{1.07}
\newcommand{\DojoResult}[2]{%
  \makebox[2.34em][r]{#1}\,\textcolor{DojoSep}{/}\,\makebox[3.21em][r]{#2\%}}
\newcommand{\DojoScore}[1]{%
  \makebox[2.34em][r]{#1}\,\textcolor{DojoSep}{/}\,\makebox[3.21em][c]{---}}
\newcommand{\DojoHead}{%
  \multicolumn{1}{l}{\sffamily\bfseries Model} &
  \sffamily\bfseries Average & \sffamily\bfseries Generalization &
  \sffamily\bfseries Precision & \sffamily\bfseries Long-Horizon &
  \sffamily\bfseries Memory & \sffamily\bfseries Open \\
}
\resizebox{\linewidth}{!}{%
\begin{tabular}{lcccccc}
\rowcolor{DojoMint}
\multicolumn{7}{l}{\rule[-0.62em]{0pt}{2.05em}\color{DojoTeal}\sffamily\bfseries\large Without benchmark-specific fine-tuning} \\
\addlinespace[2pt]
\DojoHead
\midrule
Claude Fable 5.2
  & \DojoScore{64.90} & --- & --- & --- & --- & --- \\
\textcolor{DojoTeal}{\textbf{DM1-Flash}}
  & \DojoResult{44.41}{35.03} & \DojoResult{43.75}{38.06} & \DojoResult{35.78}{25.33}
  & \DojoResult{40.77}{21.58} & \DojoResult{49.84}{48.11} & \DojoResult{51.91}{42.08} \\
Claude Opus 5.5
  & \DojoScore{39.40} & --- & --- & --- & --- & --- \\
GPT-6 Astra
  & \DojoResult{28.97}{22.48} & \DojoResult{33.36}{30.50} & \DojoResult{12.65}{4.00}
  & \DojoResult{21.45}{8.25} & \DojoResult{43.04}{38.67} & \DojoResult{34.36}{31.00} \\
Claude Fable 5.1
  & \DojoScore{27.60} & --- & --- & --- & --- & --- \\
DeepSeek V4.1 Flash
  & \DojoResult{2.99}{1.92} & \DojoResult{2.42}{1.67} & \DojoResult{1.75}{0.00}
  & \DojoResult{2.12}{0.00} & \DojoResult{2.17}{1.67} & \DojoResult{6.50}{6.25} \\
GPT-5.5
  & \DojoResult{1.13}{0.88} & \DojoResult{0.19}{0.00} & \DojoResult{0.42}{0.00}
  & \DojoResult{0.51}{0.00} & \DojoResult{1.67}{1.67} & \DojoResult{2.87}{2.75} \\
\addlinespace[1pt]
\midrule
\addlinespace[6pt]
\rowcolor{DojoGray}
\multicolumn{7}{l}{\rule[-0.62em]{0pt}{2.05em}\color{DojoDark}\sffamily\bfseries\large With benchmark-specific fine-tuning} \\
\addlinespace[2pt]
\DojoHead
\midrule
PhysBrain-1.5-VLA-3B
  & \DojoResult{50.47}{45.78} & \DojoResult{51.71}{47.39} & \DojoResult{52.25}{44.75}
  & \DojoResult{55.78}{44.92} & \DojoResult{64.25}{64.00} & \DojoResult{28.35}{27.83} \\
GigaBrain-0.8-WAM-Preview
  & \DojoResult{45.38}{39.43} & \DojoResult{53.51}{46.28} & \DojoResult{42.82}{33.25}
  & \DojoResult{52.04}{39.42} & \DojoResult{55.28}{55.11} & \DojoResult{23.25}{23.08} \\
Era0
  & \DojoResult{43.80}{38.58} & \DojoResult{47.87}{41.67} & \DojoResult{43.26}{36.08}
  & \DojoResult{50.16}{39.67} & \DojoResult{57.70}{56.33} & \DojoResult{20.03}{19.17} \\
WALL-WM-2.0-Preview
  & \DojoResult{44.80}{38.51} & \DojoResult{46.01}{38.06} & \DojoResult{44.70}{38.17}
  & \DojoResult{57.58}{42.25} & \DojoResult{69.68}{69.33} & \DojoResult{6.02}{4.75} \\
WorldScape Policy 2.5-Preview
  & \DojoResult{42.45}{36.05} & \DojoResult{42.47}{36.44} & \DojoResult{44.26}{36.00}
  & \DojoResult{44.55}{27.83} & \DojoResult{62.94}{62.22} & \DojoResult{18.03}{17.75} \\
Motubrain 2.0
  & \DojoResult{41.28}{33.91} & \DojoResult{46.62}{39.17} & \DojoResult{44.90}{35.83}
  & \DojoResult{55.06}{35.75} & \DojoResult{53.23}{52.89} & \DojoResult{6.61}{5.92} \\
\bottomrule
\end{tabular}%
}
\end{minipage}\par

\clearpage
\subsection{Supervised adaptation to humanoid manipulation}
\label{sec:humanoid}
We evaluate mobile manipulation with a simulated Unitree G1 in LocoManiLab~\cite{locomanip}. We fine-tune one DM1-Flash policy on demonstrations of 50 atomic tasks and another on demonstrations of 50 compositional tasks (\fig{locotasks}).

To assess policy generalization, we test the policies on 100 seen tasks with varied initial conditions, 123 unseen tasks with new goals in familiar scenes, and 11 tasks with new goals in unseen scenes. We retest the 100 seen tasks at three levels of domain randomization~\cite{domain} (Low, Mid, and High), varying lighting, materials, camera parameters, and scene appearance.

\plate{19-locomanilab}{locotasks}{\textbf{Simulated tasks in LocoManiLab.} The first two rows show 12 atomic tasks and the last two show 12 compositional tasks. In the atomic refrigerator task, G1 opens the door directly. In the compositional version, it must first walk to the refrigerator from a distance. Images and instructions come from the official LocoManiLab simulation demonstrations.}

\clearpage
\begin{results}{loco}{\textbf{LocoManiLab success rates (\%).} Tasks are weighted equally within each split. Atomic/compositional task counts are 50/50 for seen tasks, 46/77 for unseen tasks, and 6/5 for unseen scenes. \emph{Overall} averages over 234 tasks for policy generalization and three levels for domain randomization. Baseline overall scores are from Loco-Mani Arena.}
\setlength{\tabcolsep}{4.2pt}
\resizebox{\linewidth}{!}{%
\begin{tabular}{@{}llrrrrrrrr@{}}
\toprule
& & \multicolumn{4}{c}{Policy generalization} & \multicolumn{4}{c}{Domain randomization}\\
\cmidrule(lr){3-6}\cmidrule(lr){7-10}
Policy & Task type & Seen task & Unseen task & Unseen scene & Overall & Low & Mid & High & Overall\\
\midrule
DM1-Flash (SFT) & Atomic & 94.3 & 18.9 & 1.7 & & 94.4 & 92.9 & 85.1 &\\
& Compositional & 81.1 & 25.3 & 32.0 & & 79.5 & 74.1 & 57.4 &\\
& Average & 87.7 & 22.9 & 15.5 & \textbf{50.3} & 87.0 & 83.5 & 71.3 & \textbf{80.6}\\
\midrule
XR-1 & Atomic & 85.2 & 23.7 & 0.0 & & 90.0 & 85.4 & 70.5 &\\
& Compositional & 75.1 & 26.1 & 18.0 & & 71.1 & 57.7 & 39.5 &\\
& Average & 80.2 & 25.2 & 8.2 & 47.9 & 80.6 & 71.6 & 55.0 & 69.0\\
\midrule
DM0.5 & Atomic & 90.1 & 16.3 & 0.0 & & 89.3 & 86.9 & 83.0 &\\
& Compositional & 65.7 & 16.8 & 34.0 & & 60.8 & 58.5 & 42.5 &\\
& Average & 77.9 & 16.6 & 15.5 & 42.7 & 75.1 & 72.7 & 62.8 & 70.2\\
\midrule
$\pi_{0.5}$ & Atomic & 84.4 & 12.6 & 1.7 & & 83.5 & 81.7 & 78.8 &\\
& Compositional & 51.0 & 13.6 & 24.0 & & 44.1 & 40.7 & 34.1 &\\
& Average & 67.7 & 13.3 & 11.8 & 36.5 & 63.8 & 61.2 & 56.5 & 60.5\\
\bottomrule
\end{tabular}%
}
\end{results}

\lead{Policy generalization}
Across 234 tasks, DM1-Flash achieves an overall success rate of 50.3\%, 2.4 percentage points higher than that of XR-1~\cite{xr1} (\tab{loco}). DM1-Flash leads by 7.5 percentage points on seen tasks. On unseen tasks, it trails XR-1 by 2.3 percentage points in familiar scenes but leads by 7.3 percentage points in unseen scenes.

\lead{Domain randomization}
On the 100 seen tasks, DM1-Flash achieves an overall success rate of 80.6\% under domain randomization, 10.4 percentage points above the 70.2\% reported for DM0.5 (\tab{loco}). At the highest randomization level, DM1-Flash achieves a success rate of 71.3\%, compared with 62.8\% for DM0.5, a difference of 8.5 percentage points.

\section{Discussion}
DM1-Flash combines reasoning about \emph{what to do} with dexterous control over \emph{how to move} in a single architecture. 
We align these capabilities during large-scale pretraining and further improve closed-loop execution through online learning in simulation. 
We believe that intelligence and dexterity can reinforce each other through physical interaction. A robot's intelligence shapes how it acts, and its ability to act shapes what it can discover and learn about the world.

Consider what it means for a robot to use tools. A robot might use a key to cut through the packing tape on a box of speakers, then ask a frontier language model to simulate the room's acoustics and optimize speaker placement. How can a single policy learn to select and use both physical and digital tools in pursuit of the same goal?

Robotics is rooted in the physical world. We believe that pragmatism should guide how we design, train, and deploy robot foundation models. Progress depends on how robots learn, what they can sense, and how efficiently they operate. As we scale up training in simulation and on physical robots, we need more efficient ways to collect rollouts and learn more from each interaction. Combining established and emerging sensing technologies could give models access to physical signals and interaction trajectories missing from today's digital datasets. At deployment, an always-on robot must balance the computational demands of reasoning and dexterous control against its power and compute budgets.

DM1-Flash represents an early step toward this vision. By open-sourcing the model and its inference code, we hope to help the broader community develop general-purpose robots that learn from both the reasoning behind demonstrations and the consequences of their own actions.
\clearpage
\fancypagestyle{authors}{%
  \fancyhead[R]{\sffamily\small\color{Mute}Authors and references}%
}
\thispagestyle{authors}
\pdfbookmark[1]{Authors}{authors}
\section*{Authors}
\begin{tabular*}{\linewidth}{@{\extracolsep{\fill}}lllll@{}}
In alphabetical order: \\
Jiarui Chen & Ze Chen & Yaning Du & Oran Ge & Yunxia Han \\
Ruitao Hao & Xinran Hao & Guang Huang & Nan Jiang & Xinghui Jing \\
Jialong Li & Lianqiang Li & Kaixin Liu & Ke Liu & Yu Liu \\
Yuhao Liu & Wenguang Niu & Yang Ren & Lixia Wang & Ping Wang \\
Qi Wang & Sisi Wang & Yuanhao Wang & Yunfei Wei \\
Caolu Xu & Qi Yang & Haibin Zhang & Meng Zhang \\
Ruitao Zhang & Erjin Zhou & Yuxuan Zou \\
\end{tabular*}
\par


\begingroup
\small
\begin{thebibliography}{99}
\raggedright
\interlinepenalty=10000
\clubpenalty=10000
\widowpenalty=10000
\setlength{\itemsep}{2.5pt plus 1pt minus 1pt}
\setlength{\parskip}{0pt}
\bibitem{rt2} B. Zitkovich et al. \href{https://proceedings.mlr.press/v229/zitkovich23a}{RT-2: Vision-Language-Action Models Transfer Web Knowledge to Robotic Control}. \emph{CoRL},~2023.

\bibitem{oxe} Open X-Embodiment Collaboration. \href{https://arxiv.org/abs/2310.08864}{Open X-Embodiment: Robotic Learning Datasets and RT-X Models}. \emph{ICRA},~2024.

\bibitem{octo} D. Ghosh et al. \href{https://roboticsproceedings.org/rss20/p090.html}{Octo: An Open-Source Generalist Robot Policy}. \emph{RSS},~2024.

\bibitem{react} S. Yao et al. \href{https://arxiv.org/abs/2210.03629}{ReAct: Synergizing Reasoning and Acting in Language Models}. \emph{ICLR},~2023.

\bibitem{reflexion} N. Shinn et al. \href{https://arxiv.org/abs/2303.11366}{Reflexion: Language Agents with Verbal Reinforcement Learning}. \emph{NeurIPS},~2023.

\bibitem{inner} W. Huang et al. \href{https://proceedings.mlr.press/v205/huang23c.html}{Inner Monologue: Embodied Reasoning through Planning with Language Models}. \emph{CoRL},~PMLR 205, 2023.

\bibitem{pi0} K. Black et al. \href{https://roboticsproceedings.org/rss21/p010.html}{$\pi_0$: A Vision-Language-Action Flow Model for General Robot Control}. \emph{RSS},~2025.

\bibitem{cot} J. Wei et al. \href{https://arxiv.org/abs/2201.11903}{Chain-of-Thought Prompting Elicits Reasoning in Large Language Models}. \emph{NeurIPS},~2022.

\bibitem{ecot} M. Zawalski et al. \href{https://proceedings.mlr.press/v270/zawalski25a.html}{Robotic Control via Embodied Chain-of-Thought Reasoning}. \emph{CoRL},~PMLR 270, 2025.

\bibitem{sirius} H. Liu et al. \href{https://roboticsproceedings.org/rss19/p005.html}{Robot Learning on the Job: Human-in-the-Loop Autonomy and Learning During Deployment}. \emph{RSS},~2023.

\bibitem{umi} C. Chi et al. \href{https://www.roboticsproceedings.org/rss20/p045.html}{Universal Manipulation Interface: In-the-Wild Robot Teaching Without In-the-Wild Robots}. \emph{RSS},~2024.

\bibitem{flow} Y. Lipman et al. \href{https://arxiv.org/abs/2210.02747}{Flow Matching for Generative Modeling}. \emph{ICLR},~2023.

\bibitem{insulation} D. Driess et al. \href{https://arxiv.org/abs/2505.23705}{Knowledge Insulating Vision-Language-Action Models: Train Fast, Run Fast, Generalize Better}. \emph{NeurIPS},~2025.

\bibitem{dagger} S. Ross, G. Gordon, and D. Bagnell. \href{https://proceedings.mlr.press/v15/ross11a.html}{A Reduction of Imitation Learning and Structured Prediction to No-Regret Online Learning}. \emph{AISTATS},~2011.

\bibitem{mujoco} E. Todorov, T. Erez, and Y. Tassa. \href{https://doi.org/10.1109/IROS.2012.6386109}{MuJoCo: A Physics Engine for Model-Based Control}. \emph{IROS},~2012.

\bibitem{isaac} NVIDIA. \href{https://developer.nvidia.com/isaac/sim/}{Isaac Sim}. Robotics simulation platform.

\bibitem{packing} M. M. Krell et al. \href{https://arxiv.org/abs/2107.02027}{Efficient Sequence Packing without Cross-contamination: Accelerating Large Language Models without Impacting Performance}. \emph{arXiv:2107.02027},~2021.

\bibitem{spec} Y. Leviathan, M. Kalman, and Y. Matias. \href{https://proceedings.mlr.press/v202/leviathan23a.html}{Fast Inference from Transformers via Speculative Decoding}. \emph{ICML},~2023.

\bibitem{rest} Z. He et al. \href{https://arxiv.org/abs/2311.08252}{REST: Retrieval-Based Speculative Decoding}. \emph{NAACL},~2024.

\bibitem{dm05} Dexmal. \href{https://www.dexmal.com/blog/dm0.5/index_en.html}{DM0.5: An Open-World Foundation Model for General-Purpose Embodied Intelligence}. Technical blog, 2026.

\bibitem{skydive} OpenAI. \href{https://openai.com/index/meet-skydive/}{Meet Skydive}. 2026.

\bibitem{astra} OpenAI. \href{https://deploymentsafety.openai.com/gpt-6-3-astra/gpt-6-3-astra.pdf}{GPT-6.3 Astra System Card}. 2026.

\bibitem{aloha} T. Z. Zhao et al. \href{https://www.roboticsproceedings.org/rss19/p016.html}{Learning Fine-Grained Bimanual Manipulation with Low-Cost Hardware}. \emph{RSS},~2023.

\bibitem{soarm} Hugging Face. \href{https://huggingface.co/docs/lerobot/so101}{SO-101}. LeRobot documentation.

\bibitem{roborefit} Y. Lu et al. \href{https://arxiv.org/abs/2308.00640}{VL-Grasp: A 6-DoF Interactive Grasp Policy for Language-Oriented Objects in Cluttered Indoor Scenes}. \emph{IROS},~2023.

\bibitem{roboafford} Y. Tang et al. \href{https://doi.org/10.1145/3746027.3758209}{RoboAfford: A Dataset and Benchmark for Enhancing Object and Spatial Affordance Learning in Robot Manipulation}. \emph{ACM Multimedia},~2025.

\bibitem{sharerobot} Y. Ji et al. \href{https://arxiv.org/abs/2502.21257}{RoboBrain: A Unified Brain Model for Robotic Manipulation from Abstract to Concrete}. \emph{CVPR},~2025.

\bibitem{vabench} Y. Yuan et al. \href{https://arxiv.org/abs/2505.08548}{From Seeing to Doing: Bridging Reasoning and Decision for Robotic Manipulation}. \emph{ICLR},~2026.

\bibitem{pointbench} L. Cheng et al. \href{https://arxiv.org/abs/2505.09990}{PointArena: Probing Multimodal Grounding Through Language-Guided Pointing}. \emph{arXiv:2505.09990},~2025.

\bibitem{robopoint} W. Yuan et al. \href{https://arxiv.org/abs/2406.10721}{RoboPoint: A Vision-Language Model for Spatial Affordance Prediction for Robotics}. \emph{arXiv:2406.10721},~2024.

\bibitem{pio} H. Xue et al. \href{https://arxiv.org/abs/2509.25794}{Point-It-Out: Benchmarking Embodied Reasoning for Vision Language Models in Multi-Stage Visual Grounding}. \emph{arXiv:2509.25794},~2025.

\bibitem{robospatial} C. H. Song et al. \href{https://arxiv.org/abs/2411.16537}{RoboSpatial: Teaching Spatial Understanding to 2D and 3D Vision-Language Models for Robotics}. \emph{CVPR},~2025.

\bibitem{roborefer} E. Zhou et al. \href{https://arxiv.org/abs/2506.04308}{RoboRefer: Towards Spatial Referring with Reasoning in Vision-Language Models for Robotics}. \emph{NeurIPS},~2025.

\bibitem{mindcube} Q. Wang et al. \href{https://arxiv.org/abs/2506.21458}{MindCube: Spatial Mental Modeling from Limited Views}. \emph{ICLR},~2026.

\bibitem{cambrian} S. Tong et al. \href{https://arxiv.org/abs/2406.16860}{Cambrian-1: A Fully Open, Vision-Centric Exploration of Multimodal LLMs}. \emph{NeurIPS},~2024.

\bibitem{blink} X. Fu et al. \href{https://arxiv.org/abs/2404.12390}{BLINK: Multimodal Large Language Models Can See but Not Perceive}. \emph{ECCV},~2024.

\bibitem{gemini} Gemini Robotics Team. \href{https://arxiv.org/abs/2503.20020}{Gemini Robotics: Bringing AI into the Physical World}. \emph{arXiv:2503.20020},~2025.

\bibitem{physbrain} DeepCybo Team. \href{https://arxiv.org/abs/2609.14973}{PhysBrain 1.5: From Vision-Language Models to Physical Foundation Models}. \emph{arXiv:2609.14973},~2026, Table~4.

\bibitem{hy} Z. Wang et al. \href{https://arxiv.org/abs/2607.12894}{Hy-Embodied-VLM-1.0: Efficient Physical-World Agents}. \emph{arXiv:2607.12894},~2026, Tables~1--2.

\bibitem{challenge} RoboChallenge Team. \href{https://robochallenge.ai/docs/robochallenge_techreport_ZERO.pdf}{RoboChallenge Zero: A Continually Evolving Benchmark for Zero-Shot Evaluation on Real Robots}. Technical report, 2026. \href{https://robochallenge.ai/leaderboard?selectBenchmark=zero}{Leaderboard}.

\bibitem{liberopro} X. Zhou et al. \href{https://arxiv.org/abs/2510.03827}{LIBERO-PRO: Towards Robust and Fair Evaluation of Vision-Language-Action Models Beyond Memorization}. \emph{arXiv:2510.03827},~2025. \href{https://github.com/CWRU-AISM/LIBERO-PRO\#-libero-pro-model-leaderboard}{Evaluation results}.

\bibitem{libero} B. Liu et al. \href{https://arxiv.org/abs/2306.03310}{LIBERO: Benchmarking Knowledge Transfer for Lifelong Robot Learning}. \emph{NeurIPS},~2023.

\bibitem{ragevla} A. L. Singh and S. Kanjilal. \href{https://arxiv.org/abs/2611.23517}{RageVLA: Augmentation-Trained Perception and Action for State-of-the-Art Robustness on LIBERO}. \emph{arXiv:2611.23517},~2026.

\bibitem{pi05} Physical Intelligence. \href{https://arxiv.org/abs/2504.16054}{$\pi_{0.5}$: A Vision-Language-Action Model with Open-World Generalization}. \emph{arXiv:2504.16054},~2025.

\bibitem{robolab} J. X. Yang et al. \href{https://arxiv.org/abs/2604.09860}{RoboLab: A High-Fidelity Simulation Benchmark for Analysis of Task Generalist Policies}. \emph{arXiv:2604.09860},~2026. \href{https://research.nvidia.com/labs/srl/projects/robolab/leaderboard.html}{Leaderboard}.

\bibitem{geo} L. Yang et al. \href{https://arxiv.org/abs/2611.30632}{GeoMerge-OPD: Balanced Skill Integration in Vision-Language-Action Models}. \emph{arXiv:2611.30632},~2026, Table~2.

\bibitem{atrope} G. Ye et al. \href{https://arxiv.org/abs/2612.37738}{Ordered Action Transport for Generative Robot Policies}. \emph{arXiv:2612.37738},~2026, Table~2.

\bibitem{prewam} W. Chi et al. \href{https://arxiv.org/abs/2611.31901}{PreWAM: Exploring the Design of Latent Future Prediction for World-Action Modeling}. \emph{arXiv:2611.31901},~2026, Table~2.

\bibitem{saferobo} P. Li et al. \href{https://arxiv.org/abs/2612.35137}{SafeRobo: Real-World Data for Training Generalist Robots in Safe Manipulation}. \emph{arXiv:2612.35137},~2026, Table~6.

\bibitem{openwam} Y. Wang et al. \href{https://arxiv.org/abs/2609.07398}{OpenWAM: An Open, Modular Exploration Towards Systematic World-Action Model Pretraining}. \emph{arXiv:2609.07398},~2026.

\bibitem{prismwam} T. Xin et al. \href{https://arxiv.org/abs/2610.26564}{PrismWAM: Decoupling State Representations in World Action Models}. \emph{arXiv:2610.26564},~2026, Table~2.

\bibitem{fasterwam} W. Zhao et al. \href{https://arxiv.org/abs/2608.04404}{Faster-WAM: Efficient Inference-Time Future Conditioning for Robust World Action Models}. \emph{arXiv:2608.04404},~2026.

\bibitem{cosmos3} NVIDIA. \href{https://research.nvidia.com/labs/cosmos-lab/cosmos3/technical-report.pdf}{Cosmos 3: Omnimodal World Models for Physical AI}. Technical report, 2026.

\bibitem{dreamzero} S. Ye et al. \href{https://arxiv.org/abs/2602.15922}{World Action Models are Zero-shot Policies}. \emph{arXiv:2602.15922},~2026.

\bibitem{fast} K. Pertsch et al. \href{https://www.roboticsproceedings.org/rss21/p012.html}{FAST: Efficient Action Tokenization for Vision-Language-Action Models}. \emph{RSS},~2025.

\bibitem{groot} NVIDIA. \href{https://huggingface.co/nvidia/GR00T-N1.6-3B}{Isaac GR00T N1.6}. Model card, 2025.

\bibitem{dojo} T. Chen et al. \href{https://arxiv.org/abs/2607.04434}{RoboDojo: A Unified Sim-and-Real Benchmark for Comprehensive Evaluation of Generalist Robot Manipulation Policies}. \emph{arXiv:2607.04434},~2026. \href{https://robodojo-benchmark.com/leaderboard?bench=sim}{Simulation leaderboard}.

\bibitem{locomanip} D. Wang et al. \href{https://arxiv.org/abs/2610.30876}{LocoManiLab: A Unified Testbed for Data, Policies, Controllers, and Deployment in Humanoid Loco-Manipulation}. \emph{arXiv:2610.30876},~2026, Tables~2--3.

\bibitem{domain} J. Tobin et al. \href{https://arxiv.org/abs/1703.06907}{Domain Randomization for Transferring Deep Neural Networks from Simulation to the Real World}. \emph{IROS},~2017.

\bibitem{xr1} Xiaomi Robotics Team. \href{https://arxiv.org/abs/2607.15330}{Xiaomi-Robotics-1: Scaling Vision-Language-Action Models with over 100K Hours of Real-World Trajectories}. \emph{arXiv:2607.15330},~2026.
\end{thebibliography}
\endgroup
\end{document}